\documentclass[9pt]{ieeeconf}

\usepackage{bm} 
\usepackage{siunitx}
\robustify\bfseries
\usepackage{booktabs}
\usepackage{tabularx}
\usepackage{xcolor}
\usepackage{multirow}
\usepackage{cuted}
\usepackage{capt-of}
\usepackage{pifont}

\hypersetup{
    colorlinks=true,
    linkcolor=blue,
    citecolor=magenta,
    urlcolor=blue
}

\usepackage[capitalize,nameinlink]{cleveref}
\crefname{equation}{}{}
\Crefname{equation}{Equation}{Equations}

\title{Magnifier3R: A Feed-Forward 3R Framework for Ultra High-Resolution Aerial Imagery}

\addauthor{Liyuan Lou}{1,3}
\addauthor{Zhe Shen}{1,3}
\addauthor{Yifei Yu}{1}
\addauthor{Tengfei Wang}{1}
\addauthor{Chao Pang}{2}
\addauthor{Xin Wang}{1,4}
\addauthor{Zongqian Zhan}{1}

\addaffiliation{1}{School of Geodesy and Geomatics, Wuhan University, Wuhan, 430079, China}
\affiliationbreak
\addaffiliation{2}{School of Artificial Intelligence, Wuhan University}
\affiliationbreak
\addaffiliation{3}{$\ast$}{Equal contribution.}
\addaffiliation{4}{$\dagger$}{Corresponding author.}

\begin{document}
\bstctlcite{IEEEexample:BSTcontrol}

\makeatletter
\apptocmd{\ieeeconf@@maketitle}{%
  \begingroup
    \centering
    \includegraphics[width=0.97\textwidth]{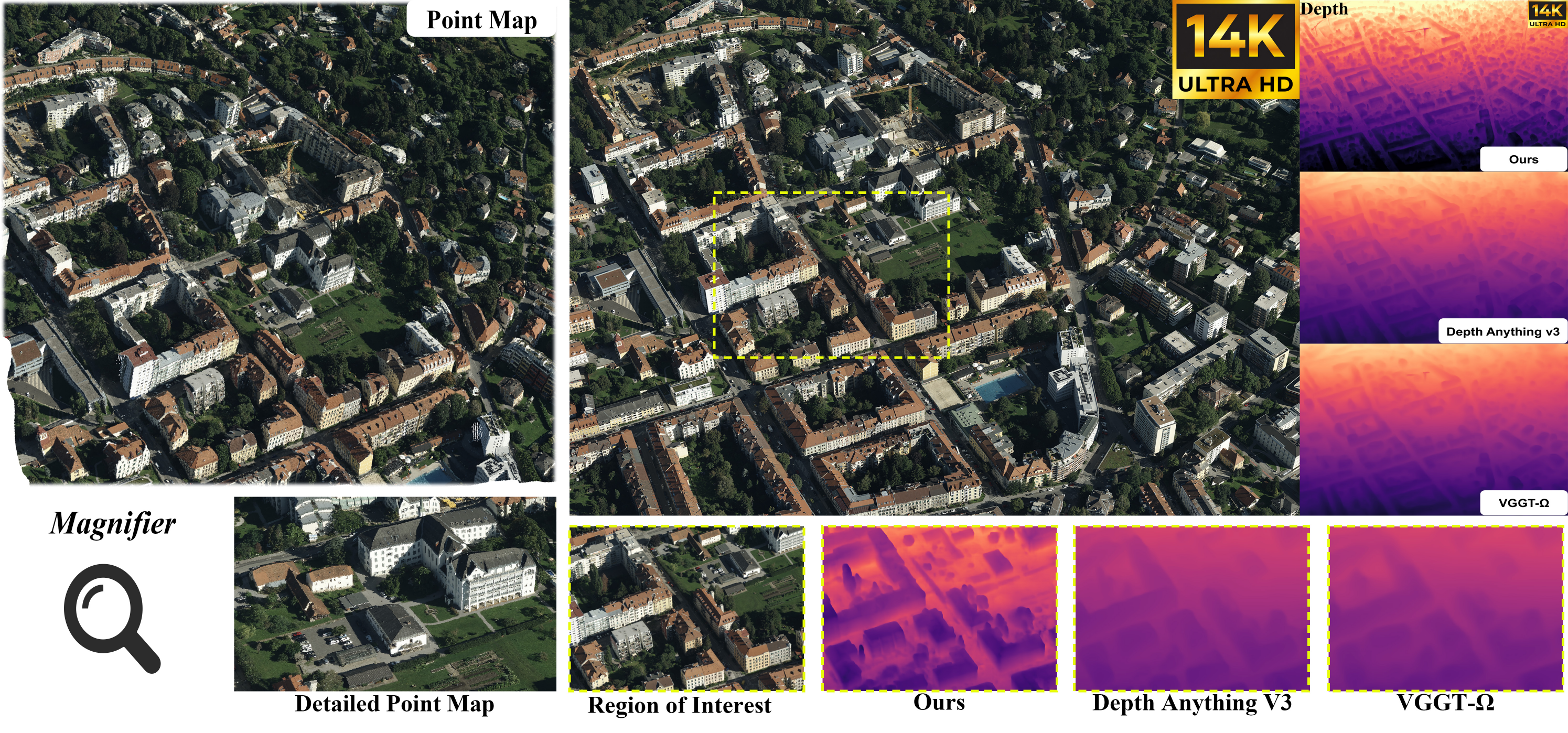}\par
    \captionof{figure}{\textbf{Ultra high-resolution 3D reconstruction.}
      For 14K aerial imagery (center), \textit{Magnifier3R} predicts high-fidelity depth maps
      and dense, geometrically consistent 3D point maps (left). Highlighted in the yellow dashed box,
      two state-of-the-art baselines, Depth Anything 3~\cite{lin2025depth}
      and VGGT-$\Omega$~\cite{wang2026vggt} suffer from severe over-smoothing
      and fail to delineate individual buildings, whereas \textit{Magnifier3R} preserves sharp
      object boundaries and fine structural contours with seamless spatial continuity.}
    \label{fig:teaser}
  \endgroup
}{}{\PackageError{icme-submission}{Cannot place first-page teaser}{Check the ieeeconf class title command.}}
\makeatother

\maketitle

\begin{abstract}

Feed-forward 3D reconstruction (3R) has recently garnered significant attention for its ability to infer 3D scene geometry and camera poses in a single forward pass.
However, applying such models to ultra high-resolution (UHR) imagery (e.g., 14K--20K aerial captures) typically necessitates tailored adaptation by substantial downsampling resize, ignoring fine-scale visual cues such as sharp boundaries and thin structures.
We introduce \textit{Magnifier3R}, a tile-wise feed-forward 3R framework for efficient and robust UHR 3D reconstruction. Specifically, each UHR image is adaptively partitioned into local tiles paired with a downsampled global context view, whose tokens are processed through \textit{tile-wise alternating attention} (TWAA), enabling fine-grained structural refinement while maintaining cross-view geometric coherence. With LoRA attention adaptation and targeted camera head fine-tuning over a frozen encoder and dense head, \textit{Magnifier3R} merges tile predictions into native-resolution geometry. Evaluation on four UHR aerial benchmarks (Toronto, Vaihingen, Dortmund, and Austria) confirms that our \textit{Magnifier3R} achieves state-of-the-art performance. Notably, \textit{Magnifier3R} reduces depth AbsRel by 22.9\% on Austria, lowers point map completeness error by 21.1\% on Toronto, and boosts pose AUC@$1^\circ$ from 30.00\% to 50.00\% on Vaihingen. Project page: \url{https://louliyuan.github.io/Magnifier3R/}.
\end{abstract}

\section{Introduction}
\label{sec:intro}
Reconstructing real-world 3D scene geometry from 2D images is a fundamental task of computer vision, with applications in robotics, autonomous navigation, digital city etc.
In this context, ultra high-resolution (UHR) imagery is a common input for accurate 3D reconstruction, as it captures both the overall scene layout and fine geometric structures such as sharp object boundaries~\cite{rottensteiner2014results}.

Recent feed-forward 3D reconstruction (3R) methods~\cite{wang2025vggt, wang2026vggt, wang2026pi, lin2025depth} predict scene geometry from multiple images in a single forward pass, offering an efficient alternative to traditional iterative optimization pipelines, i.e.,  Structure-from-Motion (SfM) pipelines~\cite{schonberger2016structure, zhan2025sfm}.
However, they struggle with collections of UHR images (e.g., 20K $\times$ 14K aerial captures), which demand the preservation of sharp boundaries and thin structures within each individual UHR image while maintaining global geometric consistency across views.
Directly applying standard feed-forward 3R pipelines to UHR images typically requires substantial downsampling prior to feature extraction with DINO~\cite{oquab2023dinov2, simeoni2025dinov3}. This preprocessing discards rich visual information, including fine-grained architectural details, sharp boundaries, and thin structures that are visible only at ultra high-resolution, leaving subsequent cross-view geometric reasoning deprived of essential fine-scale cues. As illustrated in Fig.~\ref{fig:teaser}, aggressive downsampling causes state-of-the-art feed-forward baselines, including Depth Anything 3~\cite{lin2025depth} and VGGT-$\Omega$~\cite{wang2026vggt}, to suffer from severe over-smoothing and fail to delineate individual buildings. In contrast, \textit{Magnifier3R} preserves sharp structural boundaries with seamless spatial continuity.

To address high-resolution depth estimation, patch-based methods have been explored to combine global context with local detail~\cite{li2024patchfusion, li2024patchrefiner}. However, crop-wise refinement precludes direct interaction among high-resolution patches, and overlap-based aggregation increases inference cost. More recently, URGT~\cite{cui2026any} adapts VGGT~\cite{wang2025vggt} to jointly process patches from a single image for depth and surface-normal estimation, explicitly promoting intra-image consistency. Nevertheless, these approaches are inherently limited to single-image formulations and do not jointly estimate camera poses and shared scene geometry across multiple views. These limitations motivate a unified attention framework that combines tile-wise refinement with global information exchange across both tiles and views, thereby eliminating tile-boundary discontinuities and promoting geometrically consistent multi-view 3D reconstruction.

Our main contributions are summarized as follows:

\begin{itemize}
\item We introduce \textit{Magnifier3R}, a tile-wise feed-forward 3R framework for UHR multi-view 3D reconstruction. It features a novel \textit{tile-wise alternating attention} (TWAA) mechanism to jointly process local high-resolution details and global cross-view geometric context.
\item We design a parameter-efficient adaptation strategy with a two-stage training scheme. Specifically, we apply Low-Rank Adaptation (LoRA) exclusively to the attention blocks, followed by targeted camera head fine-tuning to align pose predictions with tile-enriched features.
\item Extensive evaluations on UHR aerial benchmarks (Toronto, Vaihingen, Dortmund, and Austria) and standard high-resolution benchmarks demonstrate that \textit{Magnifier3R} achieves state-of-the-art performance in UHR depth, camera pose, and point map estimation while faithfully recovering crisp structural details.
\end{itemize}

\begin{figure*}[t]
\centering
\includegraphics[width=0.95\textwidth]{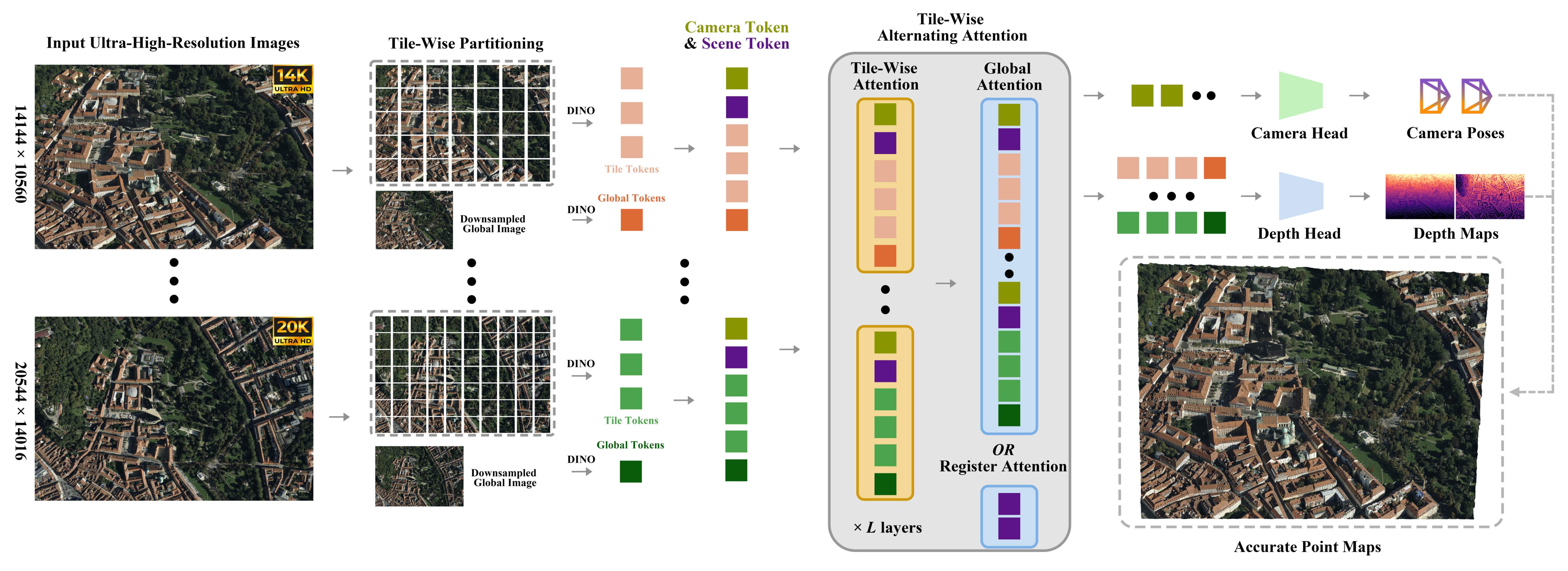}
\caption{\textbf{Overview of the \textit{Magnifier3R} architecture.} Each UHR image is adaptively partitioned into local tiles paired with a downsampled global view, encoded by DINOv3, and processed with camera and scene tokens through $L$ layers of \textit{tile-wise alternating attention} (TWAA) before decoding camera poses, depth maps, and 3D point maps.}
\label{fig:architecture}
\vspace{-0.3cm}
\end{figure*}

\section{Related Work}
\label{sec:related_work}

\subsection{Feed-Forward Multi-View Reconstruction}
Unlike iterative optimization solutions (including Structure-from-Motion (SfM)~\cite{schonberger2016structure, zhan2025sfm} and Multi-View Stereo (MVS)~\cite{schonberger2016pixelwise, furukawa2010accurate}) that suffer from high latency and brittleness, feed-forward 3R methods predict dense scene geometry and camera parameters in a single forward pass.
DUSt3R~\cite{wang2024dust3r} and MASt3R~\cite{leroy2024grounding} predict pairwise 3D representations and dense correspondences, while VGGT~\cite{wang2025vggt}, $\pi^3$~\cite{wang2026pi}, Depth Anything 3~\cite{lin2025depth}, and MapAnything~\cite{keetha2026mapanything} scale to multi-image sets by jointly reasoning over camera poses, depth maps, and 3D points through alternating intra- and cross-view attention. VGGT-$\Omega$~\cite{wang2026vggt} further replaces a subset of global attention layers with lightweight register attention to reduce the quadratic cost of cross-view interaction. Nevertheless, these models are trained predominantly on standard-resolution data ($\leq$1K) and rely on aggressive downsampling, which discards fine-grained visual cues and limits their effectiveness on UHR imagery. Extending this paradigm, we explore how high-resolution tile features can be effectively leveraged to facilitate joint geometric reasoning alongside global image contexts.

\subsection{High-Resolution Scene Geometry Estimation}
PatchFusion~\cite{li2024patchfusion} and PatchRefiner~\cite{li2024patchrefiner} combine global context with local patch refinement for high-resolution monocular depth estimation, and PatchRefiner V2~\cite{li2026patchrefiner} improves efficiency through a lightweight refinement branch and coarse-to-fine feature modulation. URGT~\cite{cui2026any} further introduces cross-patch interaction for joint depth and surface normal estimation from a single image. Taking a complementary approach, Prior Depth Anything~\cite{chen2026depth} fuses incomplete physical depth measurements with dense monocular predictions, unifying depth completion, super-resolution, and inpainting within a single framework. Despite incorporating global context or external priors, these single-image formulations do not jointly estimate camera poses and geometry across views. In the realm of multi-view reconstruction, HD-VGGT~\cite{chen2026hd} bridges this gap by combining low-resolution geometric reasoning with guided high-resolution feature upsampling and refinement. In contrast, our approach directly integrates detail-bearing tile tokens alongside global image tokens into the multi-view attention backbone, allowing fine-grained local details to interact with global representations and participate in cross-view geometric reasoning prior to depth and camera prediction.

\subsection{Parameter-Efficient Adaptation}
LoRA~\cite{hu2021lora} enables efficient fine-tuning of pretrained models by injecting trainable low-rank updates while freezing the original weights. For feed-forward reconstruction, Fin3R~\cite{ren2026fin3r} combines encoder-only distillation with a customized re-normalization LoRA mechanism while keeping the multi-view decoder frozen. In contrast, our strategy applies standard LoRA exclusively to the tile-wise and global attention blocks to facilitate tile--global interactions, while keeping both the image encoder and the dense prediction head frozen. Subsequently, we fine-tune only a lightweight camera head to align pose prediction with the tile-enriched features.

\section{Method}
\label{sec:method}

\subsection{Overview}
Given a set of ultra high-resolution (UHR) images $\mathcal{I} = \{I_i\}_{i=1}^{N}$ with $I_i \in \mathbb{R}^{3 \times H_i \times W_i}$, \textit{Magnifier3R} predicts the corresponding camera parameters and depth maps:
\begin{equation}
    \{(g_i, D_i)\}_{i=1}^N = f(I_1, \ldots, I_N),
    \label{eq:overview}
\end{equation}
where $D_i \in \mathbb{R}^{H \times W}$ is the ultra high-resolution depth map of image $I_i$, and $g_i = (q_i, t_i, f_i) \in \mathbb{R}^9$ concatenates the rotation quaternion $q_i \in \mathbb{R}^4$, translation vector $t_i \in \mathbb{R}^3$, and field of view $f_i \in \mathbb{R}^2$. Each image is adaptively partitioned into tiles and paired with a downsampled global view, both of which are tokenized by a DINOv3 encoder~\cite{simeoni2025dinov3}. These tokens, together with camera tokens and scene tokens, are processed by the proposed \textit{tile-wise alternating attention} module (Section~\ref{sec:tile_attention}), and the resulting features are decoded into depth maps and camera parameters.

\subsection{Tile-wise Partitioning and Tokenization}
For each input image $I_i$ with native resolution $H_i \times W_i$, we adaptively partition it into $K_i$ tiles $\{I_{ik}^t\}_{k=1}^{K_i}$ with resolution of $H_t \times W_t$ and downsample $I_i$ into a global view $I_i^g$ of resolution $H_g \times W_g$. Both the tiles and the global view are encoded by a DINOv3-initialized vision transformer~\cite{simeoni2025dinov3} with patch size $p$, yielding global feature tokens $G_i^F = \mathrm{DINO}(I_i^g) \in \mathbb{R}^{H'W' \times C}$ for $I_i^g$, where $H' = H_g/p$ and $W' = W_g/p$, and tile feature tokens $T_{ik}^F = \mathrm{DINO}(I_{ik}^t) \in \mathbb{R}^{H_t'W_t' \times C}$, where $H_t' = H_t / p$ and $W_t' = W_t / p$ denote the token-grid height and width of each tile.

Similar to VGGT-$\Omega$~\cite{wang2026vggt}, we append the \textit{camera token} $z_i^{\mathrm{cam}} \in \mathbb{R}^{1 \times C}$ and sixteen \textit{scene tokens} $z_i^{\mathrm{scene}} \in \mathbb{R}^{16 \times C}$ for each image $I_i$, and concatenate them into the image-level special tokens $S_i =[z_i^{\mathrm{cam}};z_i^{\mathrm{scene}}]\in \mathbb{R}^{17\times C}$.
$S_i$ is shared across the global tokens $G_i^F$ and tile tokens $\{T_{ik}^F\}_{k=1}^{K_i}$ of image $I_i$.
The camera token is used to estimate camera parameters, while the scene tokens aggregate global scene information. These special tokens are initialized with one of two learnable embeddings depending on whether the corresponding view is designated as the reference image~\cite{wang2025vggt}.

\subsection{Tile-wise Alternating Attention}
\label{sec:tile_attention}
Inspired by the fact that VGGT-$\Omega$~\cite{wang2025vggt} replaces 25\% of the global attention layers with register attention, to handle UHR aerial with more dense input, \textit{Magnifier3R} employs similar architecture to jointly process global and tile tokens, introducing \textit{tile-wise alternating attention} (TWAA). As shown in Fig.~\ref{fig:architecture}, each layer $\ell \in \{1, \ldots, L\}$ consists of a \textit{tile-wise attention} stage followed by either a \textit{global attention} or a \textit{register attention} stage.

\noindent\textbf{Tile-wise attention.}
For each image $I_i$, its image-level special tokens $S_i^{\ell}$, global view tokens $G_i^{F\ell}$, and tile tokens $\{T_{ik}^{F\ell}\}_{k=1}^{K_i}$ are processed by the tile-wise attention block $\mathcal{F}_{\ell}^{\mathrm{uni}}$ under an asymmetric (unidirectional) attention pattern:
\begin{equation}
\begin{aligned}
    &\big[\widetilde{S}_i^{\ell}; \widetilde{G}_i^{F\ell}; \widetilde{T}_{i1}^{F\ell}; \ldots; \widetilde{T}_{iK_i}^{F\ell}\big] \\
    &\qquad = \mathcal{F}_{\ell}^{\mathrm{uni}}\!\left(\big[S_i^{\ell}; G_i^{F\ell}; T_{i1}^{F\ell}; \ldots; T_{iK_i}^{F\ell}\big]; \mathcal{P}_i\right),
\end{aligned}
\label{eq:frame_attention}
\end{equation}
where $[\cdot;\cdot]$ denotes token concatenation and $\mathcal{P}_i$ denotes the position embeddings from the mapped tile coordinates. To prevent newly introduced tile tokens from perturbing the pretrained global and camera representations, $[S_i^{\ell}; G_i^{F\ell}]$ attend strictly within themselves (masking out all tile tokens as keys and values), whereas the tile tokens $\{T_{ik}^{F\ell}\}_{k=1}^{K_i}$ attend to the full sequence to absorb global context and camera anchors while exchanging fine-grained details within the same view.

\noindent\textbf{Global and register attention.}
Following the tile-wise attention stage, \textit{Magnifier3R} performs cross-view interaction using either global attention or register attention. For global-attention layers ($\ell \in \mathcal{L}_{\mathrm{global}}$), the updated special, tile, and global tokens from all $N$ input images are concatenated:
\begin{equation}
    Z^\ell =
    \operatorname{Concat}_{i=1}^{N}
    \left[
        \widetilde{S}_i^\ell;
        \widetilde{G}_i^{F\ell};
        \widetilde{T}_{i1}^{F\ell};
        \ldots;
        \widetilde{T}_{iK_i}^{F\ell}
    \right].
    \label{eq:cross_view_tokens}
\end{equation}
The complete sequence is then processed by a cross-view global-attention block as $Z^{\ell+1} = \mathcal{G}_{\ell}(Z^\ell)$, enabling direct information exchange among global and tile tokens across different views.

For register-attention layers ($\ell \in \mathcal{L}_{\mathrm{register}}$), only the camera and scene (register) tokens from all images participate in cross-view attention:
\begin{equation}
    \left[S_1^{\ell+1}; \ldots; S_N^{\ell+1}\right]
    =
    \mathcal{R}_{\ell}
    \left(
        \left[\widetilde{S}_1^\ell; \ldots;
        \widetilde{S}_N^\ell\right]
    \right).
    \label{eq:register_attention}
\end{equation}
The global and tile tokens pass through this stage unchanged and subsequently interact with the updated special tokens in later layers. Consistent with~\cite{wang2026vggt}, we use $L=24$ layers in total, comprising 19 global-attention layers and 5 register-attention layers.
\subsection{Attention Adaptation and Camera Pose Refinement}
\label{sec:attention_adaptation}

The \textit{tile-wise alternating attention} described above alters the input distribution that the original VGGT-$\Omega$~\cite{wang2026vggt} blocks were trained on. To adapt their model to our modified interaction pattern, we apply low-rank adaptation (LoRA)~\cite{hu2021lora} to the joint query--key--value and output projections in both the frame-wise and global attention blocks. For each adapted projection, the weight is parameterized as
\begin{equation}
    W = W_0 + \frac{\alpha}{r}BA,
    \label{eq:lora}
\end{equation}
where $W_0$ is the pretrained weight, $A$ and $B$ are trainable low-rank matrices, $r$ is the adapter rank, and $\alpha$ is a scaling parameter. We set $r=8$ and $\alpha=8$.

\begin{figure*}[t]
\centering
\includegraphics[width=0.9\textwidth]{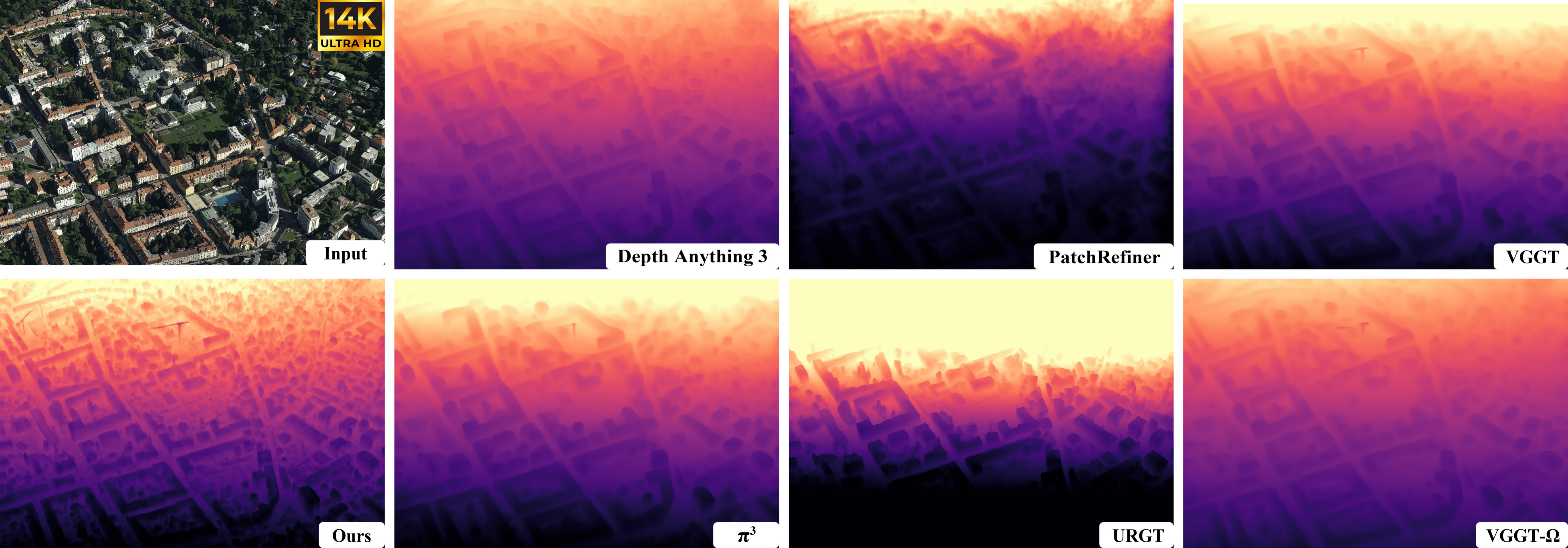}
\caption{\textbf{Qualitative comparison of depth estimation on the 14K Austria scene.} Compared with six state-of-the-art baselines, \textit{Magnifier3R} (bottom-left) successfully preserves crisp building footprints, fine street canyons, and thin structures such as tower cranes, while maintaining smooth global depth transitions. Conversely, full-image feed-forward baselines (Depth Anything 3, VGGT, $\pi^3$, and VGGT-$\Omega$) suffer from severe over-smoothing. Meanwhile,  PatchRefiner produces overly dark and blurred predictions, and URGT exhibits extreme depth scale collapse.}
\label{fig:qualitative_depth_comparison_14K}
\vspace{-0.1cm}
\end{figure*}

\subsection{Decoding}
\label{sec:decoding}

\noindent\textbf{Camera.}
For camera pose estimation, we retain the camera head architecture of VGGT-$\Omega$~\cite{wang2026vggt}. Specifically, the special tokens $\{S_i\}_{i=1}^N$ (comprising the camera and scene tokens) produced by the TWAA blocks are jointly processed across views by a lightweight Transformer, followed by an MLP that maps each updated camera token to the camera parameters $(g_1, \ldots, g_N)$. Because TWAA alters the context in which camera tokens interact with global and tile tokens, we additionally fine-tune the camera head in the second training stage to accommodate the tile-enriched features (see Section~\ref{sec:training}).

\noindent\textbf{Depth.}
For depth estimation, we also retain the dense prediction head of VGGT-$\Omega$~\cite{wang2026vggt} to decode both global and tile features. This head combines convolutional layers with a lightweight MLP and pixel-shuffle upsampling to predict per-pixel depth and associated confidence. The individual tile depth predictions are then mapped back to their corresponding image coordinates and merged to produce the final full-resolution depth map. More details on adaptive tiling, parent-frame 2D RoPE alignment, and valid-mask blending can be found in Section~\ref{ssec:supp_tiling} of the supplementary material.

\subsection{Training}
\label{sec:training}

We train \textit{Magnifier3R} in two stages. In the first stage, we optimize only the LoRA parameters in the TWAA blocks (Section~\ref{sec:attention_adaptation}) while keeping the image encoder and the original prediction heads frozen. This adaptation is supervised by a joint objective combining camera, global depth, and tile depth losses:
\begin{equation}
    \mathcal{L}_{\mathrm{attn}}
    =
    \lambda_{\mathrm{cam}}\mathcal{L}_{\mathrm{cam}}
    +
    \lambda_{\mathrm{global}}\mathcal{L}_{\mathrm{global}}
    +
    \lambda_{\mathrm{tile}}\mathcal{L}_{\mathrm{tile}},
    \label{eq:training_loss}
\end{equation}
where $\lambda_{\mathrm{cam}}$, $\lambda_{\mathrm{global}}$, and $\lambda_{\mathrm{tile}}$ denote the loss balancing weights. In the second stage, we freeze the attention backbone (including the learned LoRA parameters) and the dense prediction head, and fine-tune only the camera head using $\mathcal{L}_{\mathrm{cam}}$ to align pose estimation with the tile-enriched features. More details regarding training loss could be found in  Section~\ref{sec:training_losses} of supplementary material.

\section{Experiments}
\subsection{Experimental Setup}

\subsubsection{Datasets}
We evaluate \textit{Magnifier3R} on four large-format ultra high-resolution (UHR) aerial benchmarks: Toronto (11500 $\times$ 7500) and Vaihingen~\cite{rottensteiner2014results} (7680 $\times$ 13824), Dortmund~\cite{nex2015isprs} ($8176 \times 6132$), and Austria (14144 $\times$ 10560 at 14K and 20544 $\times$ 14016 at 20K). Additional evaluations on standard high-resolution benchmarks (ETH3D, Booster, and Middlebury 2014) and 20K qualitative results are provided in the supplementary material (Section~\ref{sec:supp_datasets} and Section~\ref{sec:supp_experiments}).

\subsubsection{Metrics}
To assess depth estimation, we report the absolute relative error (AbsRel; lower is better), root mean squared error (RMSE; lower is better), and $\delta_{0.25}$ (higher is better), which measures the percentage of pixels where the ratio between predicted and ground-truth depth falls within a defined threshold.
For camera pose estimation, we report the standard AUC (higher is better), computed over the success rate of image pairs whose relative rotation and translation errors fall below varying angular thresholds. Point map quality is assessed using accuracy (Acc.) and completeness (Comp.) relative to GT point clouds.

\subsubsection{Implementation details}
To ensure fairness, all methods are evaluated using identical input pairs (with single-view baselines evaluated on the corresponding target views), ground-truth references, and evaluation protocols (with \textit{Magnifier3R} additionally processing local tiles). Further implementation and tiling details are provided in Section~\ref{sec:supp_implementation} of the supplementary material.

\subsection{Ultra High-Resolution Depth Estimation}

\begin{table*}[t]
\centering
\caption{\textbf{Ultra High-Resolution Depth Estimation} on Toronto~\cite{rottensteiner2014results}, Vaihingen~\cite{rottensteiner2014results}, and Austria benchmarks. Best and second-best results are highlighted in \textbf{bold} and \underline{underlined}, respectively. PR and DA3 denote  PatchRefiner and DepthAnything3.}
\label{tab:aerial_depth_estimation}
\footnotesize
\setlength{\tabcolsep}{4pt}
\begin{tabularx}{\textwidth}{l*{3}{>{\centering\arraybackslash}X}*{3}{>{\centering\arraybackslash}X}*{3}{>{\centering\arraybackslash}X}}
\toprule
\multicolumn{1}{c}{\multirow{3}{*}{Method}}
& \multicolumn{3}{c}{Toronto}
& \multicolumn{3}{c}{Vaihingen}
& \multicolumn{3}{c}{Austria} \\
\cmidrule(lr){2-4}\cmidrule(lr){5-7}\cmidrule(lr){8-10}
& AbsRel $\downarrow$ & RMSE $\downarrow$ & $\delta_{0.25}$ $\uparrow$
& AbsRel $\downarrow$ & RMSE $\downarrow$ & $\delta_{0.25}$ $\uparrow$
& AbsRel $\downarrow$ & RMSE $\downarrow$ & $\delta_{0.25}$ $\uparrow$ \\
\midrule
PR~\cite{li2024patchrefiner}  & 0.0098 & 27.86 & 97.20\% & 0.0099 & 11.79 & 88.00\% & 0.0502 & 89.94 & 29.62\% \\
URGT~\cite{cui2026any} & 0.0091 & 25.43 & 97.58\% & 0.0118 & 14.02 & 83.91\% & 0.0262 & 48.21 & 41.08\% \\
MASt3R~\cite{leroy2024grounding} & 0.0092 & 25.22 & 97.75\% & 0.0090 & 12.49 & 91.11\% & 0.0183 & 42.58 & 58.40\% \\
MapAnything~\cite{keetha2026mapanything} & 0.0090 & 24.62 & 97.76\% & 0.0097 & 11.47 & 88.80\%  & 0.0168 & 29.66 & 51.70\% \\
$\pi^3$~\cite{wang2026pi} & \underline{0.0083} & 22.56 & 98.14\% & \underline{0.0068} & \underline{8.28} & \underline{96.02\%} & 0.0103 & 18.38 & 64.92\% \\
DA3~\cite{lin2025depth} & 0.0090 & 24.33 & 97.94\% & 0.0079 & 9.50 & 93.24\% & 0.0119 & 21.75 & 59.61\% \\
VGGT~\cite{wang2025vggt} & 0.0085 & 23.05 & 98.05\% & 0.0082 & 9.90 & 91.48\% & 0.0116 & 20.81 & 63.81\% \\
VGGT-$\Omega$~\cite{wang2026vggt} & 0.0084 & \underline{22.15} & \underline{98.48\%} & 0.0072 & 8.56 & 95.68\% & \underline{0.0096} & \underline{13.06} & \underline{74.81\%} \\
\textbf{Ours} & \textbf{0.0077} & \textbf{21.28} & \textbf{99.81\%} & \textbf{0.0067} & \textbf{7.95} & \textbf{99.53\%} & \textbf{0.0074} & \textbf{12.95} & \textbf{74.93\%} \\
\bottomrule
\end{tabularx}
\end{table*}

\begin{figure*}[t]
\centering
\includegraphics[width=\textwidth]{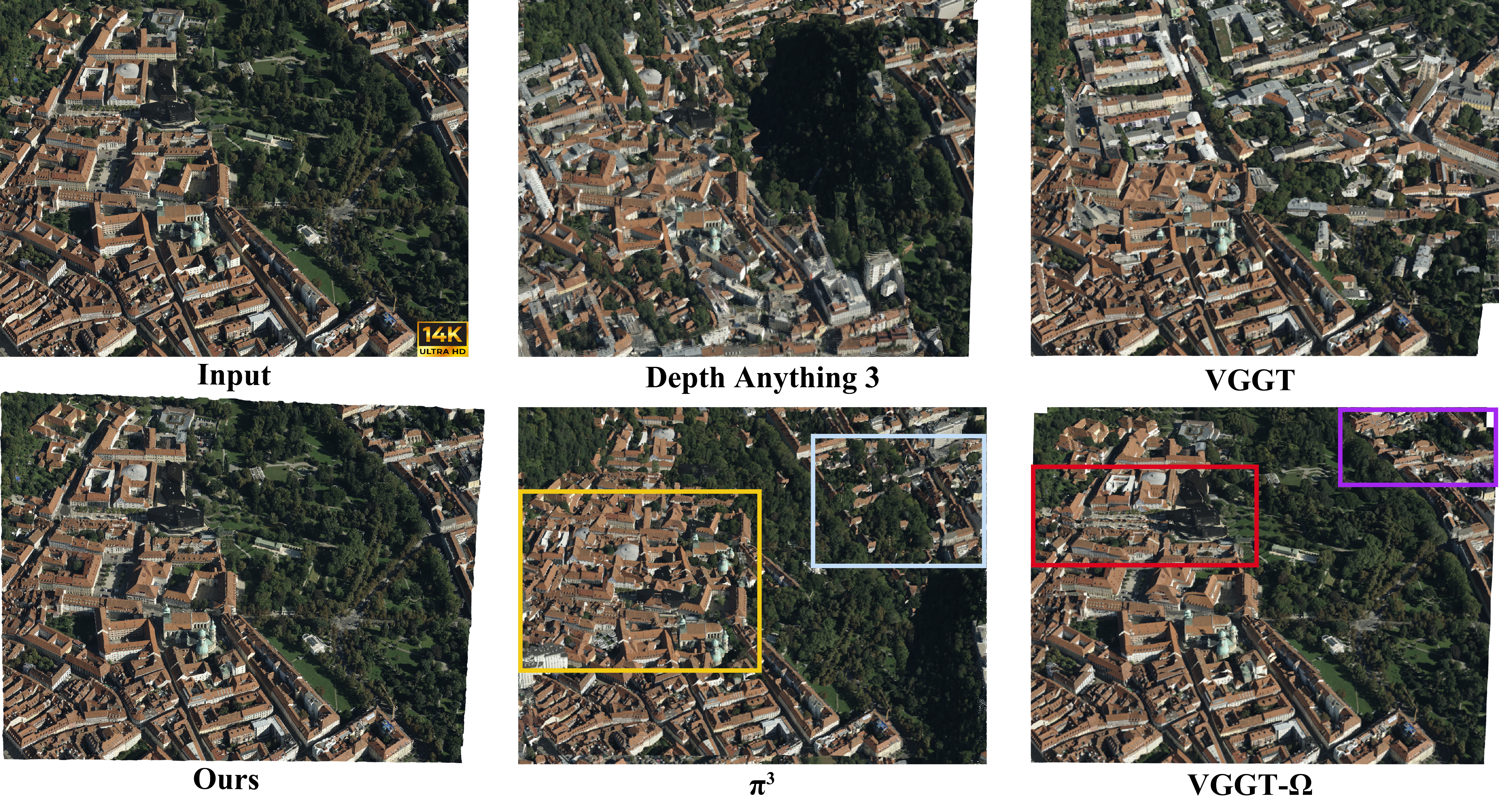}
\caption{\textbf{Qualitative comparison of 3D point map reconstruction on the 14K Austria scene.} \textit{Magnifier3R} (bottom-left) reconstructs a more complete and consistent point map with sharper boundaries. Colored boxes highlight localized misalignment, duplicated buildings, and erroneous structures in $\pi^3$ (yellow, light blue) and VGGT-$\Omega$ (red, purple).}
\label{fig:point_qualitative_comparison}
\vspace{-0.25cm}
\end{figure*}

We first evaluate \textit{Magnifier3R} against eight state-of-the-art methods on Toronto~\cite{rottensteiner2014results}, Vaihingen~\cite{rottensteiner2014results}, and Austria for quantitative depth estimation (Tab.~\ref{tab:aerial_depth_estimation}), and on the 14K Austria scene for qualitative comparison (Fig.~\ref{fig:qualitative_depth_comparison_14K}).
We utilize the publicly available pre-trained models for all baselines; notably, for DA3, we employ its largest variant, Giant (1B parameters).

As shown in Tab.~\ref{tab:aerial_depth_estimation}, our \textit{Magnifier3R} achieves the best performance across all metrics on all three aerial benchmarks. On Toronto, it reduces AbsRel from 0.0083 to \textbf{0.0077} and RMSE from 22.15 to \textbf{21.28} m compared with the second-best results, while improving $\delta_{0.25}$ from 98.48\% to \textbf{99.81\%}. On Vaihingen, \textit{Magnifier3R} lowers AbsRel to \textbf{0.0067} and RMSE to \textbf{7.95} m, increasing the threshold accuracy from 96.02\% to \textbf{99.53\%}. On Austria, it achieves the lowest AbsRel (\textbf{0.0074}, a 22.9\% relative reduction over VGGT-$\Omega$) and RMSE (\textbf{12.95} m), as well as the highest fine-scale accuracy (\textbf{74.93\%}).

Qualitative comparisons on the 14K Austria scene ( Fig.~\ref{fig:qualitative_depth_comparison_14K}) reveal that existing 3R reconstruction paradigms face a severe dilemma when scaling to UHR inputs. Full-image feed-forward baselines (Depth Anything 3, VGGT, VGGT-$\Omega$, and $\pi^3$) inevitably downsample inputs to standard lower resolutions, resulting in over-smoothed depth maps where adjacent buildings merge together and the structural boundaries of narrow streets are largely lost. Conversely, crop-based methods fail to maintain robust scale and geometric consistency at extreme resolutions. PatchRefiner exhibits skewed dynamic range with overly dark predictions and blurred local structures, while URGT experiences severe depth scale collapse and unnatural, cliff-like discontinuities across the scene.
In contrast, \textit{Magnifier3R} reliably recovers crisp building footprints, intricate rooftop geometries, and fine structures such as narrow street canyons and tower cranes, while simultaneously preserving smooth and accurate global depth transitions.

\subsection{Camera Pose Estimation}
We further evaluate camera pose estimation against six feed-forward baselines on Toronto~\cite{rottensteiner2014results}, Vaihingen~\cite{rottensteiner2014results}, and Dortmund~\cite{nex2015isprs} using the stricter AUC@$1^{\circ}$ and AUC@$10^{\circ}$ metrics (Tab.~\ref{tab:aerial_camera_pose}). \textit{Magnifier3R} achieves the best performance across both metrics on all three benchmarks. On Toronto, it matches VGGT-$\Omega$ at \textbf{100.00\%} on both AUC@$1^{\circ}$ and AUC@$10^{\circ}$, substantially outperforming the remaining baselines (71.43\% and 97.14\%). On Vaihingen, \textit{Magnifier3R} surpasses all baselines, improving AUC@$1^{\circ}$ from 30.00\% to \textbf{50.00\%} (an absolute gain of 20.00 percentage points over VGGT-$\Omega$) and AUC@$10^{\circ}$ from 86.00\% to \textbf{88.00\%}. On Dortmund, it likewise leads with \textbf{41.94\%} AUC@$1^{\circ}$ and \textbf{77.42\%} AUC@$10^{\circ}$, outperforming VGGT-$\Omega$ (35.48\% and 76.45\%) and far exceeding the remaining methods (peaking at 12.90\% and 62.26\%, respectively). These results confirm that integrating high-resolution tile features not only preserves but can actively benefit global camera pose reasoning.

\begin{table}[t]
\centering
\caption{\textbf{Camera Pose Estimation} on Toronto~\cite{rottensteiner2014results}, Vaihingen~\cite{rottensteiner2014results}, and
Dortmund~\cite{nex2015isprs} benchmarks (in \%). Best and second-best results are highlighted in \textbf{bold} and \underline{underlined}, respectively. DA3 is short for DepthAnything3.}
\label{tab:aerial_camera_pose}
\footnotesize
\setlength{\tabcolsep}{2.5pt}
\begin{tabularx}{\columnwidth}{l*{2}{>{\centering\arraybackslash}X}*{2}{>{\centering\arraybackslash}X}*{2}{>{\centering\arraybackslash}X}}
\toprule
\multicolumn{1}{c}{\multirow{3}{*}{Method}}
& \multicolumn{2}{c}{Toronto}
& \multicolumn{2}{c}{Vaihingen}
& \multicolumn{2}{c}{Dortmund} \\
\cmidrule(lr){2-3}\cmidrule(lr){4-5}\cmidrule(lr){6-7}
& AUC@ & AUC@
& AUC@ & AUC@
& AUC@ & AUC@ \\
& $1^{\circ}$$\uparrow$ & $10^{\circ}$$\uparrow$ & $1^{\circ}$$\uparrow$ & $10^{\circ}$$\uparrow$ & $1^{\circ}$$\uparrow$ & $10^{\circ}$$\uparrow$ \\
\midrule
MASt3R~\cite{leroy2024grounding} & 14.29 & 68.57 & 0.00 & 0.00 & 12.90 & 50.97 \\
MapAnything~\cite{keetha2026mapanything} & \underline{71.43} & \underline{97.14} & 20.00 & 60.00 & 0.00 & 48.06 \\
$\pi^3$~\cite{wang2026pi} & \underline{71.43} & \underline{97.14} & 20.00 & 80.00 & 6.45 & 62.26 \\
DA3~\cite{lin2025depth} & \underline{71.43} & \underline{97.14} & 0.00 & 16.00 & 9.68 & 56.45 \\
VGGT~\cite{wang2025vggt} & 57.14 & 94.29 & 20.00 & 79.00 & 0.00 & 50.65 \\
VGGT-$\Omega$~\cite{wang2026vggt} & \textbf{100.00} & \textbf{100.00} & \underline{30.00} & \underline{86.00} & \underline{35.48} & \underline{76.45} \\
\textbf{Ours} & \textbf{100.00} & \textbf{100.00} & \textbf{50.00} & \textbf{88.00} & \textbf{41.94} & \textbf{77.42} \\
\bottomrule
\end{tabularx}
\vspace{-0.412cm}
\end{table}

\subsection{Point Map Estimation}

\begin{table}[t]
\centering
\caption{\textbf{Point Map Estimation} on Toronto~\cite{rottensteiner2014results}, Vaihingen~\cite{rottensteiner2014results}, and Austria (PhotoScan pseudo-GT; see Appendix for details) in meters. Best and second-best results are highlighted in \textbf{bold} and \underline{underlined}, respectively. DA3 is short for DepthAnything3.}
\label{tab:aerial_point_map_estimation}
\footnotesize
\setlength{\tabcolsep}{2.5pt}
\begin{tabularx}{\columnwidth}{l*{2}{>{\centering\arraybackslash}X}*{2}{>{\centering\arraybackslash}X}*{2}{>{\centering\arraybackslash}X}}
\toprule
\multicolumn{1}{c}{\multirow{3}{*}{Method}}
& \multicolumn{2}{c}{Toronto}
& \multicolumn{2}{c}{Vaihingen}
& \multicolumn{2}{c}{Austria} \\
\cmidrule(lr){2-3}\cmidrule(lr){4-5}\cmidrule(lr){6-7}
& Acc. & Comp.
& Acc. & Comp.
& Acc. & Comp. \\
& $\downarrow$ & $\downarrow$ & $\downarrow$ & $\downarrow$ & $\downarrow$ & $\downarrow$ \\
\midrule
MASt3R~\cite{leroy2024grounding} & 20.602 & 16.634 & 41.189 & 29.712 & 20.563 & 15.650 \\
MapAnything~\cite{keetha2026mapanything} & 7.738 & 12.083 & 6.578 & 7.336 & 9.033 & 8.674 \\
$\pi^3$~\cite{wang2026pi} & 7.305 & 11.006 & 5.596 & 6.249 & \underline{7.965} & 7.193 \\
DA3~\cite{lin2025depth} & 8.059 & 12.382 & 15.470 & 13.612 & 27.416  & 25.036 \\
VGGT~\cite{wang2025vggt} & 7.550 & 12.368 & \textbf{4.086} & 53.546 & 9.982 & \underline{6.552}  \\
VGGT-$\Omega$~\cite{wang2026vggt} & \underline{6.943} & \underline{9.959} & 5.468 & \underline{5.626} & 8.066 & 6.613 \\
\textbf{Ours} & \textbf{6.659} & \textbf{7.860} & \underline{4.932} & \textbf{5.498} & \textbf{6.467} & \textbf{6.101} \\
\bottomrule
\end{tabularx}
\vspace{-0.3cm}
\end{table}

Point map estimation is quantitatively evaluated on Toronto~\cite{rottensteiner2014results}, Vaihingen~\cite{rottensteiner2014results}, and Austria (Tab.~\ref{tab:aerial_point_map_estimation}), and qualitatively assessed on the 14K Austria scene (Fig.~\ref{fig:point_qualitative_comparison}). On Toronto, \textit{Magnifier3R} achieves the best accuracy (\textbf{6.659} m) and completeness (\textbf{7.860} m), reducing completeness error by 21.1\% compared to VGGT-$\Omega$ (9.959 m). On Vaihingen, it attains the best completeness (\textbf{5.498} m vs. 5.626 m for VGGT-$\Omega$) and the best full-FOV accuracy (\textbf{4.932} m vs. 5.468 m for VGGT-$\Omega$). Notably, while VGGT achieves a lower accuracy error (4.086 m), it does so only by cropping inputs to 50.6\% coverage, which incurs a severe completeness degradation (53.546 m). On Austria, \textit{Magnifier3R} ranks first on both metrics, lowering accuracy error from 7.965 m ($\pi^3$) to \textbf{6.467} m (an 18.8\% relative reduction) and completeness error from 6.552 m (VGGT) to \textbf{6.101} m.

For qualitative evaluation, we further compare \textit{Magnifier3R} against four state-of-the-art feed-forward baselines on the 14K Austria scene, as illustrated in Fig.~\ref{fig:point_qualitative_comparison}. Both Depth Anything 3 and VGGT suffer from severe cross-view misalignment. Specifically, Depth Anything 3 exhibits noticeable misalignment across the building blocks on the left, while experiencing severe geometric collapse over the vegetated park on the right, leaving a large void. VGGT produces widespread displaced and overlapping building structures that intrude heavily into the upper and right park regions. While $\pi^3$ preserves relatively sharp local textures, it still suffers from pronounced geometric errors: buildings inside the yellow box are misaligned and duplicated across views, while in the light-blue box, misplaced buildings are erroneously fused with the surrounding vegetation. VGGT-$\Omega$ maintains a more coherent global layout yet yields coarser geometry with blurred architectural edges. Moreover, localized structural misalignment and distortion remain visible in the mid-left urban block (red box), and erroneous building structures appear over the upper-right park area (purple box). In contrast, \textit{Magnifier3R} reconstructs a dense, complete, and globally consistent point map that faithfully aligns with the 14K input, accurately preserving sharp building rooftops, narrow street layouts, and dense foliage without noticeable holes, duplication, or misalignment artifacts.

\section{Conclusion}
\label{sec:conclusion}

In this paper, we propose \textit{Magnifier3R}, a novel feed-forward 3R framework tailored for ultra high-resolution aerial imagery. To overcome the severe information loss caused by the aggressive downsampling in existing 3R pipelines, we introduce a tile-wise architecture anchored by \textit{tile-wise alternating attention}. This mechanism jointly processes fine-grained local tile tokens and global cross-view contexts. Coupled with a parameter-efficient two-stage adaptation scheme, \textit{Magnifier3R} effectively preserves sharp boundaries and thin structures while eliminating the tile-boundary artifacts typical of conventional crop-based methods. Extensive experiments on four UHR aerial benchmarks (Toronto, Vaihingen, Dortmund and Austria) demonstrate that our approach achieves state-of-the-art depth and point map accuracy, alongside highly robust camera pose estimation.

\bibliographystyle{IEEEtran}
\bibliography{refs}

\makeatletter
  \twocolumn[{%
    \vskip\baselineskip
    \centering
    {\huge \@title\\{\large --- Supplementary Material ---}\par}
    \vskip\baselineskip
    \ieeeconf@printtitleblock
    \vskip 1.5em
  }]
  \makeatother

\setcounter{section}{0}
\renewcommand{\thesection}{\Alph{section}}
\renewcommand{\thesectiondis}{\thesection.}
\setcounter{table}{0}
\renewcommand{\thetable}{S\arabic{table}}
\setcounter{figure}{0}
\renewcommand{\thefigure}{S\arabic{figure}}
\setcounter{equation}{0}
\renewcommand{\theequation}{S\arabic{equation}}

\renewcommand{\theHsection}{supp.\Alph{section}}
\renewcommand{\theHtable}{supp.\arabic{table}}
\renewcommand{\theHfigure}{supp.\arabic{figure}}
\renewcommand{\theHequation}{supp.\arabic{equation}}

\noindent
In this appendix, we provide additional details on our evaluation and training datasets (Section~\ref{sec:supp_datasets}), adaptive tiling, training setup, and the Austria pseudo-ground-truth evaluation protocol (Section~\ref{sec:supp_implementation}), as well as the full training loss formulations (Section~\ref{sec:training_losses}). We also report additional qualitative and quantitative experiments (Section~\ref{sec:supp_experiments}), followed by a discussion of further insights and current limitations(Section~\ref{sec:supp_limitations}).

\section{Datasets}
\label{sec:supp_datasets}
\subsection{Evaluation Datasets}
\label{ssec:supp_eval_datasets}
We evaluate \textit{Magnifier3R} across ultra-high-resolution aerial benchmarks and standard high-resolution indoor and outdoor benchmarks. For the aerial benchmarks (Toronto and Vaihingen), evaluation is performed on paired aerial imagery with airborne laser scanning (ALS) ground truth. For multi-view evaluation (ETH3D), we follow the standard protocol of randomly sampling 10 frames per scene. For stereo benchmarks (Booster and Middlebury 2014), evaluation is conducted on calibrated stereo pairs.

\begin{itemize}
    \item \textbf{Toronto}~\cite{rottensteiner2014results}:
    Toronto is a large-format urban aerial benchmark captured at $11500 \times 7500$ pixels and accompanied by ALS LiDAR ground truth. Following our paired evaluation protocol, we evaluate 7 image pairs constructed from 13 unique aerial images for camera pose, affine-aligned depth, and $\mathrm{Sim}(3)$-aligned point map estimation.

    \item \textbf{Vaihingen}~\cite{rottensteiner2014results}:
    Vaihingen is a large-format aerial benchmark consisting of false-color (near-infrared--red--green) imagery at $7680 \times 13824$ pixels paired with ALS LiDAR ground truth. We evaluate across 10 image pairs (20 aerial images) for camera pose, depth, and point map estimation.

    \item \textbf{Dortmund}~\cite{nex2015isprs}:
    Dortmund is a large-format airborne benchmark captured at $8176 \times 6132$ pixels, evaluated across 31 image pairs for camera pose estimation. Its LiDAR depth and point map ground truth are excluded from quantitative evaluation due to unvalidated registration residuals.

   \item \textbf{Austria}:
    To assess reconstruction fidelity on ultra-high-resolution imagery, we evaluate on aerial captures of an urban area in Austria. The dataset features extreme native resolutions of $14144 \times 10560$ pixels (14K) and $20544 \times 14016$ pixels (20K). These large-format aerial photographs are used for both qualitative inspection and quantitative evaluation via PhotoScan dense pseudo-GT (Section~\ref{ssec:supp_austria_eval}).

    \item \textbf{ETH3D}~[\hyperref[ref:eth3d]{\textcolor{magenta}{S1}}]:
    The high-resolution multi-view benchmark captures diverse indoor and outdoor environments using a DSLR camera. The native images have a resolution of $6048 \times 4032$ pixels, with undistorted image dimensions varying slightly across scenes. High-precision reference geometry was acquired using a terrestrial laser scanner, from which ground-truth depth maps were rendered via registered point clouds. In our experiments, we randomly sample 10 frames from each of the four 6K resolution scenes: \textit{courtyard}, \textit{kicker}, \textit{pipes}, and \textit{meadow}.

    \item \textbf{Booster}~[\hyperref[ref:booster]{\textcolor{magenta}{S2}}]:
    Booster is a high-resolution benchmark designed to assess depth estimation on challenging surfaces, such as specular reflections and transparent objects. We evaluate 38 rectified stereo pairs from the balanced training split at an image resolution of $4112 \times 3008$ pixels. Ground-truth depth maps are derived from the reference disparities using the calibrated baseline and focal length parameters.

    \item \textbf{Middlebury 2014}~[\hyperref[ref:middlebury]{\textcolor{magenta}{S3}}]:
    Middlebury 2014 is a classic high-resolution stereo benchmark featuring complex indoor scenes with intricate geometries. Reference disparity maps were captured using an active structured-light sensor. We evaluate 23 stereo pairs with publicly available ground truth, whose image widths span approximately $2\text{K}$--$3\text{K}$ pixels. Ground-truth depth is computed from reference disparities using the provided camera calibration.

\end{itemize}

\subsection{Training Data}
\label{ssec:supp_training_data}

To adapt the pretrained VGGT-$\Omega$ backbone~\cite{wang2026vggt} to ultra high-resolution 3D reconstruction while preserving its general multi-view geometric reasoning capabilities, we train on multi-view, multi-tile samples constructed by pairing overlapping views alongside high-resolution local tiles.
We first assemble a general multi-view mixture from five publicly available datasets: MVS-Synth~[\hyperref[ref:mvssynth]{\textcolor{magenta}{S4}}], ETH3D~[\hyperref[ref:eth3d]{\textcolor{magenta}{S1}}], UnrealStereo4K~[\hyperref[ref:unrealstereo4k]{\textcolor{magenta}{S5}}], TUM RGB-D~[\hyperref[ref:tumrgbd]{\textcolor{magenta}{S6}}], and Middlebury 2014~[\hyperref[ref:middlebury]{\textcolor{magenta}{S3}}]. This mixture comprises 982 unique source images from 49 scenes and sequences, yielding 574 unique two-view pairs sampled into a 4,000-entry training manifest. To ensure strict train--test separation on ETH3D, training uses 7 scenes that are completely disjoint from the 4 evaluation scenes (\textit{courtyard}, \textit{kicker}, \textit{pipes}, and \textit{meadow}; Section~\ref{sec:experiments_on_HR}).

For aerial-domain adaptation, we further incorporate multi-view imagery from SkyLume~[\hyperref[ref:skylume]{\textcolor{magenta}{S7}}] and GauU-Scene V2~[\hyperref[ref:gauuscenev2]{\textcolor{magenta}{S8}}]. For SkyLume, we organize 128 unique images into 64 non-overlapping stereo groups (64 images and 32 groups each from \texttt{main\_campus} and \texttt{tec\_school}). Each pair is associated with eight high-resolution tiles and supervised with sparse pseudo-ground truth generated by COLMAP. For GauU-Scene V2, we use 2,638 unique aerial images from four scenes.
During training, we dynamically sample groups of two to four views within each scene, allowing images to be reused across groups.
We use the ContextCapture outputs provided by the dataset for supervision. Specifically, valid depth pixels supervise depth predictions, while the provided camera poses supervise camera pose estimation. Aligned LiDAR points serve solely to verify
the depth scale and convention and are excluded from training supervision. Combined with the general training mixture, the complete training set comprises 3,748 unique source images.

\section{Implementation and Training Details}
\label{sec:supp_implementation}

\subsection{Adaptive Tiling, Parent-Frame RoPE, and Decoding}
\label{ssec:supp_tiling}

\noindent\textbf{Resolution- and Aspect-Agnostic Partitioning.}
Rather than enforcing a fixed crop grid on all inputs, \textit{Magnifier3R} specifies a target tile size  based on the backbone's token budget (with dimensions divisible by the patch size $16$) together with an overlap ratio $\rho$. Given this target tile size, each view $I_i$ is independently partitioned into an $r_i \times c_i$ grid of overlapping tiles according to its native resolution $H_i \times W_i$ and aspect ratio, ensuring full image coverage for aspect ratios within $[0.5, 2.0]$. Consequently, higher-resolution captures (such as 14K and 20K aerial imagery) naturally yield more tiles ($K_i = r_i c_i$) than 4K or 6K inputs, enabling mixed-resolution inference within a single forward pass.

\noindent\textbf{Variable-Length TWAA and Parent-Frame 2D RoPE.}
Since Transformer self-attention naturally supports variable-length token sets, TWAA accommodates varying tile counts $K_i$ across views without requiring padding to a uniform length. Specifically, \textit{tile-wise attention} processes the concatenated token sequence of each view  $[S_i^{\ell}; G_i^{F\ell} ; T_{i1}^{F\ell}; \ldots; T_{iK_i}^{F\ell}]$, while cross-view \textit{global attention} operates on the concatenated sequence across all views$\operatorname{Concat}_{i=1}^{N}[\widetilde{S}_i^\ell; \widetilde{G}_i^{F\ell}; \widetilde{T}_{i1}^{F\ell}; \ldots; \widetilde{T}_{iK_i}^{F\ell}]$. In contrast, \textit{register attention} operates exclusively on the fixed-length special tokens $[S_1^{\ell}; \ldots; S_N^{\ell}]$. Crucially, to preserve spatial coherence across different tile layouts, patch tokens within each tile retain their spatial indices relative to the parent image rather than resetting them to a tile-specific local origin. Specifically, the patch coordinates of each tile are projected to the normalized 2D coordinate system of its parent image $I_i$ via the corresponding affine crop transformation. This allows all tiles within a view to share a consistent 2D RoPE coordinate system during \textit{tile-wise attention}. In the subsequent cross-view \textit{global attention} layers, intra-view 2D positional rotations are omitted so that global and tile tokens interact purely through learned semantic and geometric representations alongside the camera and scene tokens.

\noindent\textbf{Valid-Mask Decoding and Blending.}
At the decoding stage, the dense prediction head independently processes each refined tile token map according to its patch grid dimensions. The resulting tile depth maps are reprojected back to the corresponding parent image plane and blended exclusively within the valid pixel mask of each tile (excluding padded regions), producing seamless full-resolution depth predictions.

\begin{figure*}[!tp]
\centering
\includegraphics[width=0.95\textwidth]{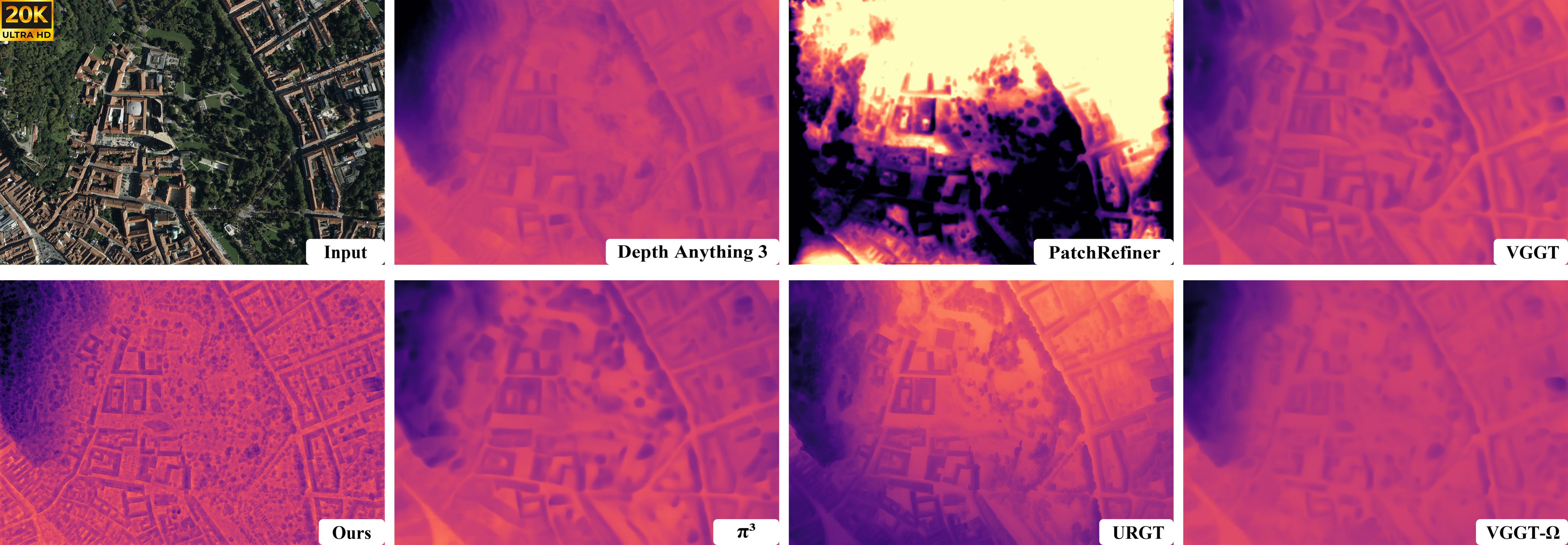}
\caption{\textbf{Qualitative comparison of depth estimation on the 20K Austria scene.} Compared with six state-of-the-art baselines, \textit{Magnifier3R} (bottom-left) preserves sharp building boundaries, intricate courtyards structures, narrow street canyons, and fine details of tree crowns while maintaining coherent global depth transitions. Full-image feed-forward baselines (Depth Anything 3, VGGT, $\pi^3$, and VGGT-$\Omega$) suffer from severe over-smoothing. PatchRefiner collapses with upper-region over-exposure and dark contrast clipping, and URGT preserves only partial coarse contours while leaving most dense building outlines blurred with an uneven global depth shift.}
\label{fig:qualitative_depth_comparison_20K}
\end{figure*}

\begin{figure*}[!tp]
\centering
\includegraphics[width=0.95\textwidth]{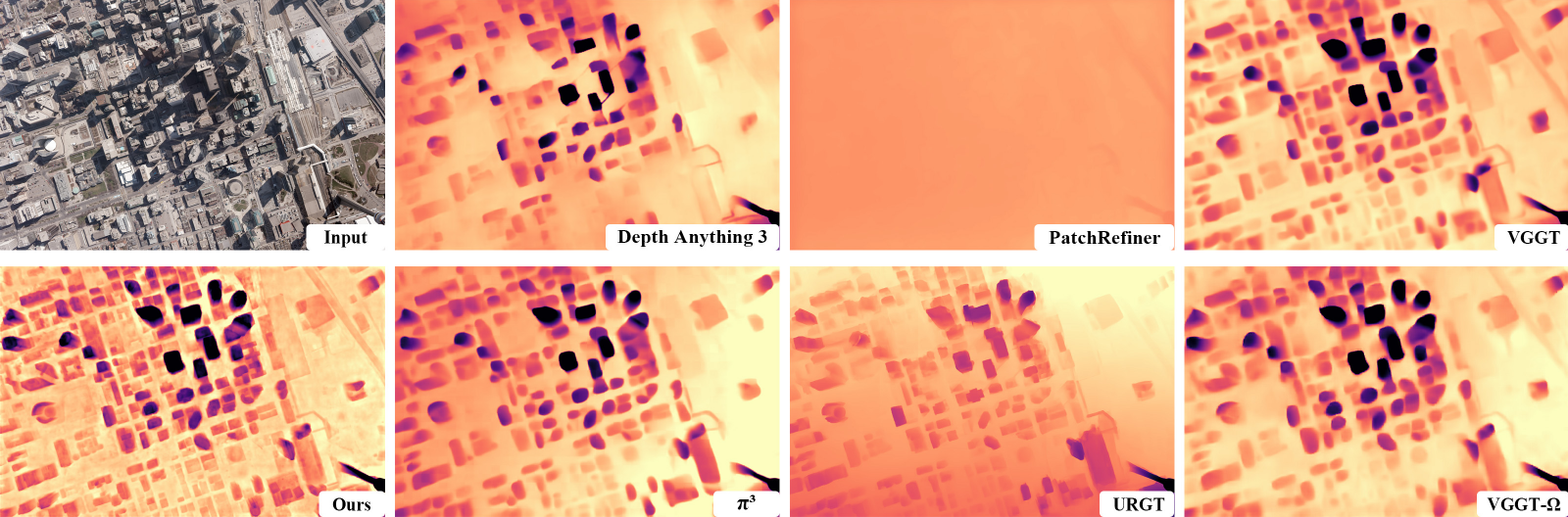}
\caption{\textbf{Qualitative comparison of depth estimation on Toronto.} Compared with six state-of-the-art baselines, \textit{Magnifier3R} (bottom-left) delineates sharp high-rise building boundaries, clearly separates adjacent skyscrapers, and captures fine details of the street grid and corridor structures in the bottom-right region while maintaining coherent globally consistent depth transitions. Full-image feed-forward baselines (Depth Anything 3, VGGT, $\pi^3$, and VGGT-$\Omega$) suffer from substantial oversmoothing due to downsampling, blurring narrow streets and merging adjacent towers. PatchRefiner collapses into a nearly uniform featureless map and URGT exhibits severe contrast compression with washed-out geometry in the upper-right blocks.}
\label{fig:qualitative_depth_comparison_toronto}
\end{figure*}

\begin{figure*}[!tp]
\centering
\includegraphics[width=0.95\textwidth]{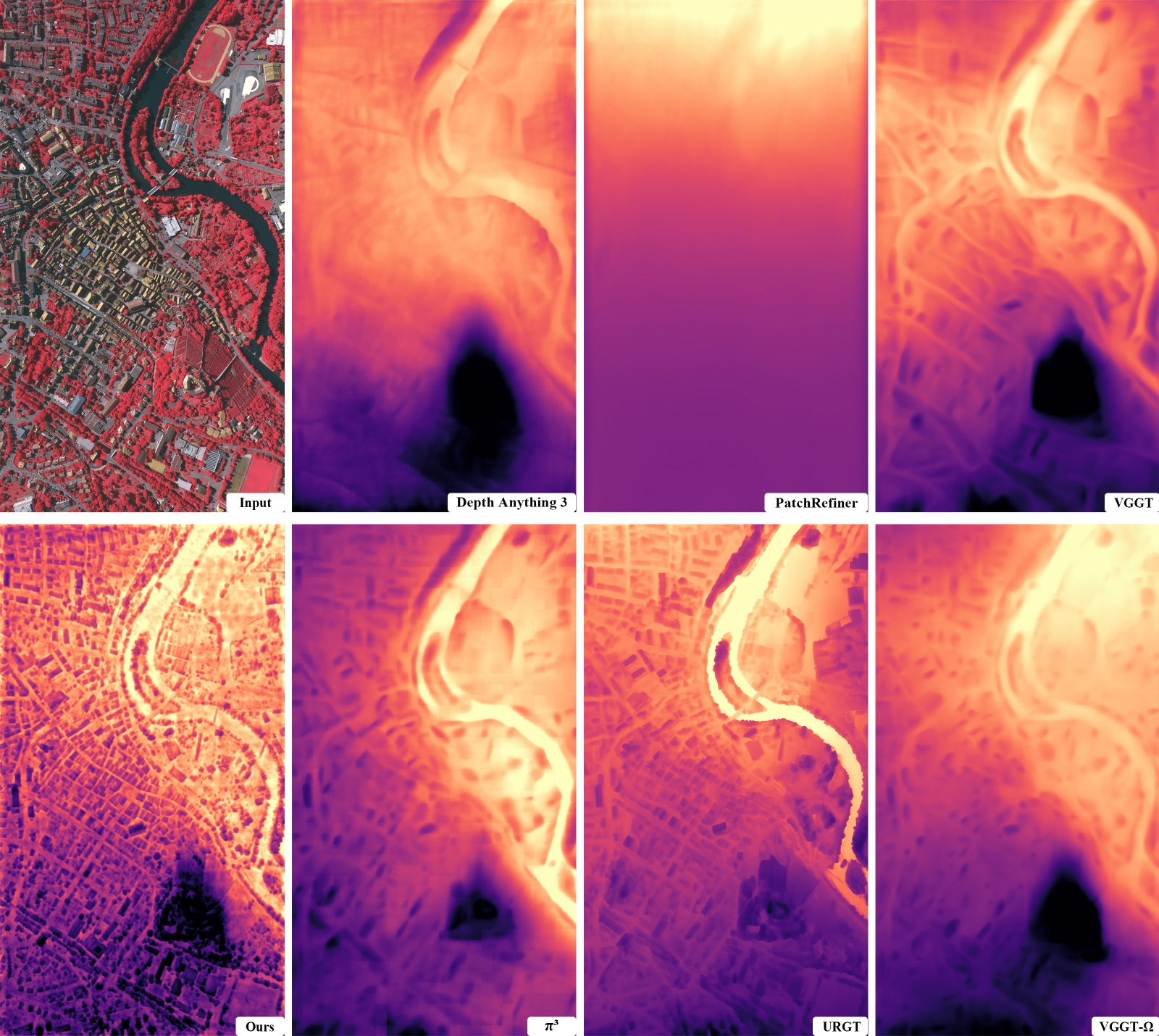}
\caption{\textbf{Qualitative comparison of depth estimation on Vaihingen.} Compared with six state-of-the-art baselines, \textit{Magnifier3R} (bottom-left) preserves full vertical field-of-view coverage while clearly resolving crisp residential rooftops, narrow street networks, riverbanks, bridges, and fine tree canopies. VGGT severely blurs architectural details due to padding-compressed token resolution, and together with Depth Anything 3 and VGGT-$\Omega$, exhibits localized dark artifacts in the lower-right region, while $\pi^3$ likewise suffers from over-smoothing. Moreover, under a common color scale, PatchRefiner degenerates into a smooth vertical gradient with no discernible structural geometry. Although URGT recovers clearer coarse contours than the other five baselines, it still exhibits substantial loss of fine detail and pronounced contrast distortion along the river corridor.}
\label{fig:qualitative_depth_comparison_Vaihigen}
\end{figure*}

\begin{figure*}[!tp]
\centering
\includegraphics[width=0.95\textwidth]{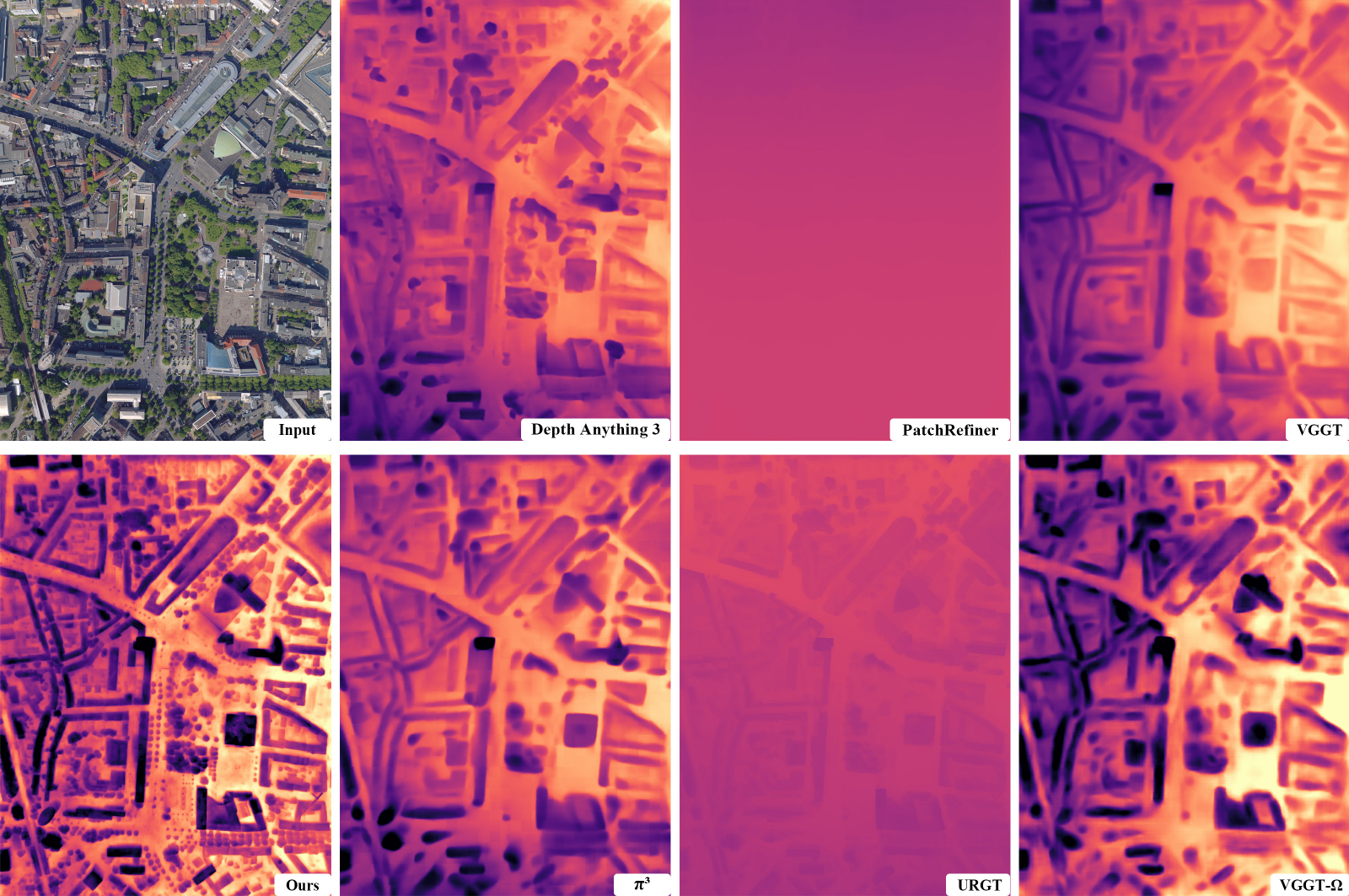}
\caption{\textbf{Qualitative comparison of depth estimation on Dortmund.} Compared with six state-of-the-art baselines, \textit{Magnifier3R} (bottom-left) maintains full scene coverage and captures sharp multi-wing building boundaries, well-defined inner courtyards, narrow street canyons, and individual tree crowns along the central plaza. VGGT blurs inner courtyards and building structures while introducing a noticeable lateral depth tilt. Depth Anything 3, $\pi^3$, and VGGT-$\Omega$ over-smooth roof ridges, courtyard interiors, and tree clusters due to input downsampling. Furthermore, under a common color scale, PatchRefiner collapses into a flat uniform plane with no visible geometry, and URGT exhibits severe contrast collapse that leaves only faint building silhouettes.}
\label{fig:qualitative_depth_comparison_Dortmund}
\end{figure*}

\begin{figure*}[p]
\centering
\includegraphics[width=\textwidth,height=\textheight,keepaspectratio]{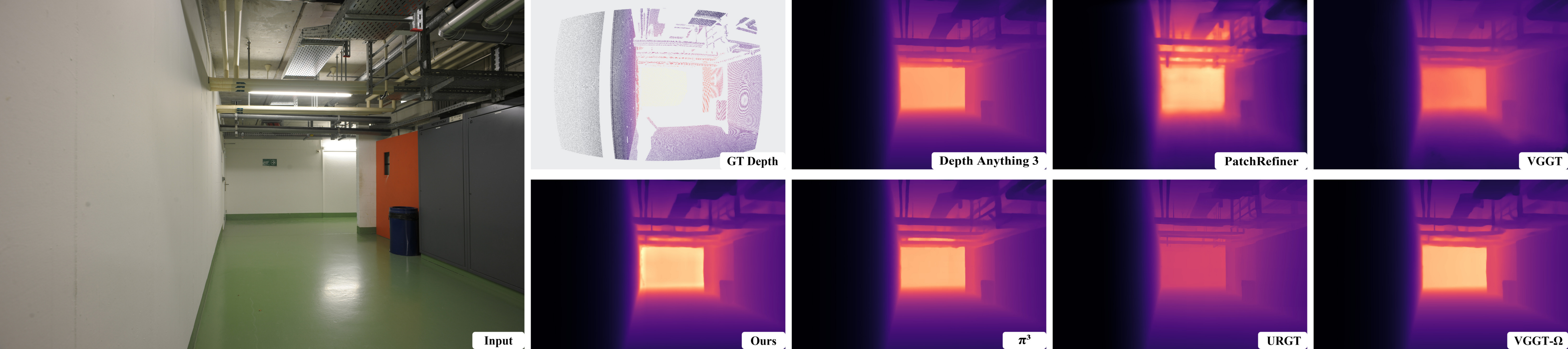}
\caption{\textbf{Qualitative comparison of depth estimation on ETH3D (\textit{pipes}).} Compared with six state-of-the-art baselines, \textit{Magnifier3R} (labeled \textit{Ours}, bottom-left of the depth grid) crisply resolves the overhead network of thin pipes, perforated cable trays, and slender vertical suspension rods while preserving smooth planar walls and full depth range to the distant back wall. Full-image baselines (Depth Anything 3, VGGT, $\pi^3$, and VGGT-$\Omega$) blur or break thin hanger rods and dense pipe clusters, PatchRefiner suffers from severe blockiness and far-depth halo bleeding into ceiling gaps, and URGT compresses the distant corridor depth scale.}
\label{fig:qualitative_depth_comparison_ETH3D}
\end{figure*}

\begin{figure*}[p]
\centering
\includegraphics[width=\textwidth,height=\textheight,keepaspectratio]{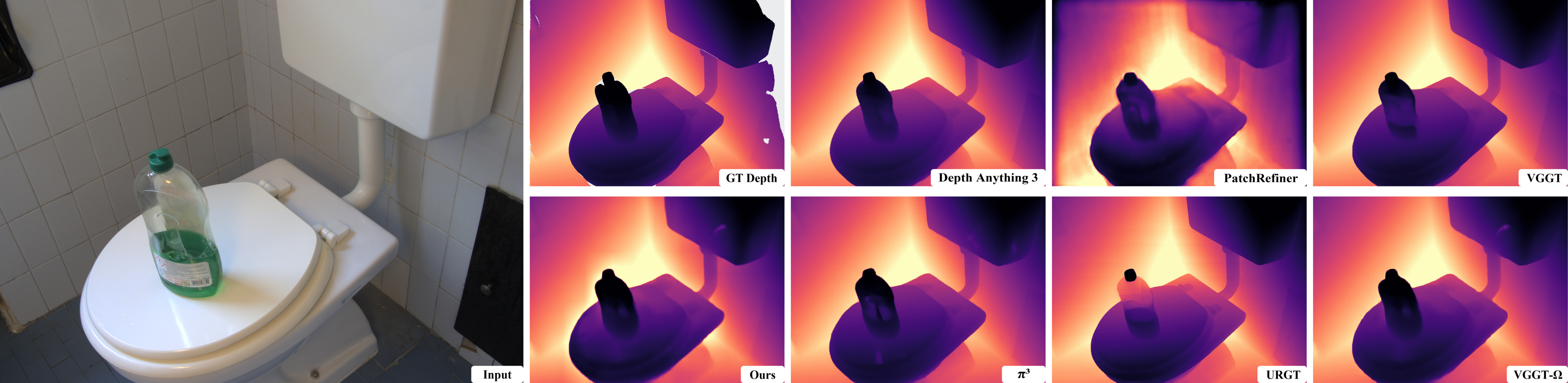}
\caption{\textbf{Qualitative comparison of depth estimation on Booster (\textit{toilet}).} \textit{Magnifier3R} (labeled \textit{Ours}, bottom-left of the depth grid) reconstructs the upright transparent plastic bottle on the specular ceramic toilet lid as a complete, solid near-depth silhouette matching \textit{GT Depth}, while preserving sharp occlusion boundaries across the lid hinges, flush pipe, and cistern. By contrast, URGT suffers a severe see-through failure where the clear bottle body disappears into background wall depth (leaving only the opaque cap visible), $\pi^3$, Depth Anything 3, and VGGT exhibit partial internal transparency collapse or boundary erosion, and PatchRefiner produces vertical patch-grid streaking with wide halos.}
\label{fig:qualitative_depth_comparison_Booster}
\end{figure*}

\begin{figure*}[p]
\centering
\includegraphics[width=\textwidth,height=\textheight,keepaspectratio]{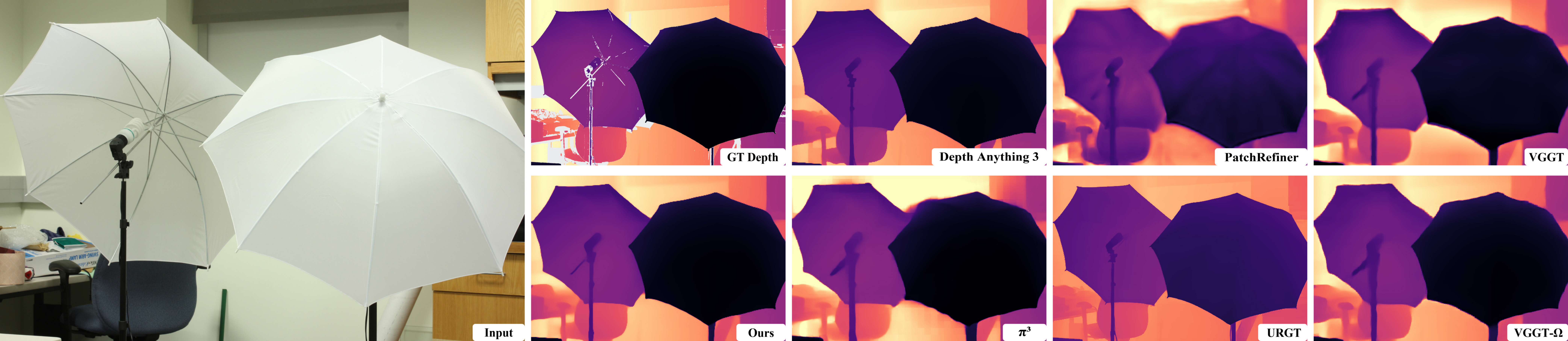}
\caption{\textbf{Qualitative comparison of depth estimation on Middlebury 2014 (\textit{umbrella}).} \textit{Magnifier3R} (labeled \textit{Ours}, bottom-left of the depth grid) captures sharp polygonal canopy silhouettes and clearly separates the internal strobe head, vertical stand, and thin diagonal stretcher rod inside the left umbrella while keeping the foreground right canopy smooth and uniform. VGGT and $\pi^3$ produce rounded or smeared canopy borders with background haloing, Depth Anything 3 and VGGT-$\Omega$ exhibit jagged overlap edges and fade out the thin internal diagonal rod, PatchRefiner introduces heavy perimeter halos and blotchy purple artifacts across the right canopy, and URGT severely compresses foreground depth separation between the two umbrellas.}
\label{fig:qualitative_depth_comparison_Middlebury}
\end{figure*}

\begin{figure*}[p]
\centering
\includegraphics[width=\textwidth,height=\textheight,keepaspectratio]{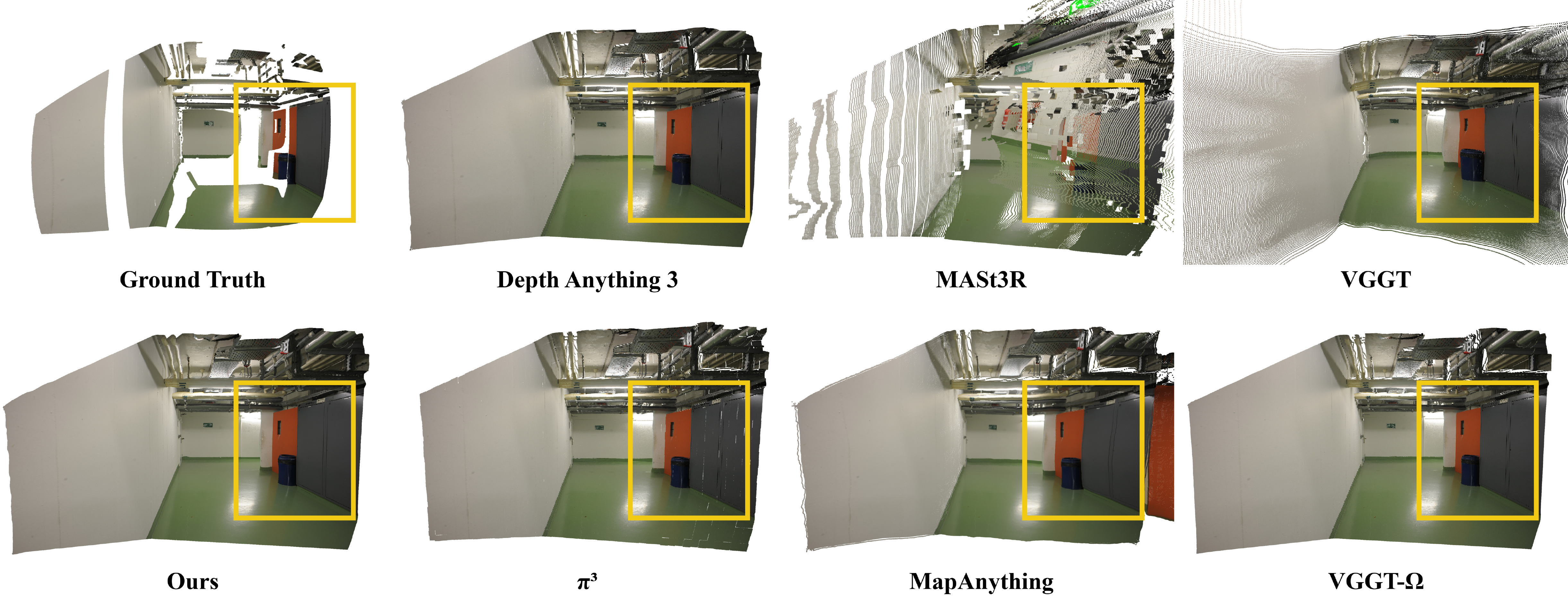}
\caption{\textbf{Qualitative comparison of 3D point map estimation on ETH3D (\textit{pipes}).} Solid yellow boxes highlight the corridor interior across all panels. \textit{Magnifier3R} (labeled \textit{Ours}, bottom-left) reconstructs watertight cabinet and floor surfaces with straight ceiling pipes and complete LiDAR gap filling, whereas baselines suffer from scanline fragmentation (MASt3R), sparse dispersion and wall bowing (VGGT), grid-seam pinholes ($\pi^3$), pipe tearing (DA3, VGGT-$\Omega$), or a duplicated orange wall (MapAnything).}
\label{fig:qualitative_depth_comparison_ETH3D_point}
\end{figure*}

\begin{figure*}[p]
\centering
\includegraphics[width=\textwidth,height=\textheight,keepaspectratio]{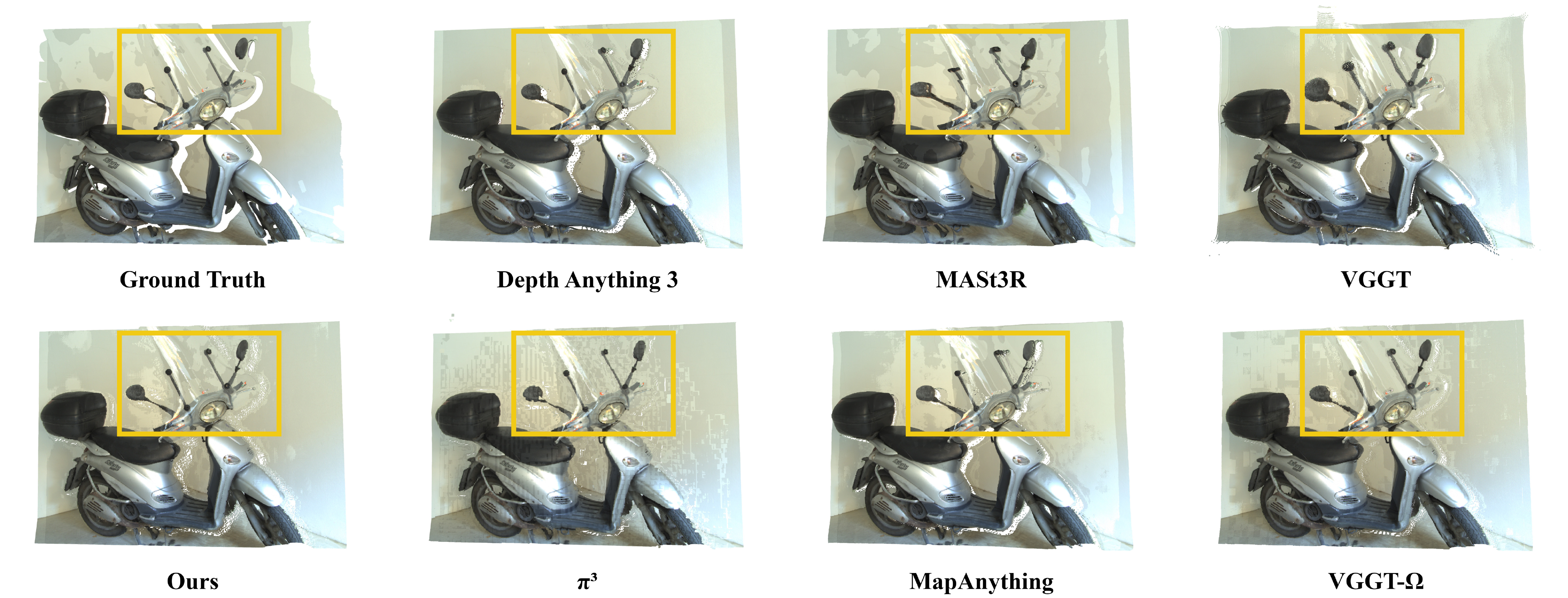}
\caption{\textbf{Qualitative comparison of 3D point map estimation on Booster (\textit{motorcycle}).} Solid yellow boxes highlight the curved transparent windshield, thin rearview mirrors, and parallax disocclusion boundary. \textit{Magnifier3R} (labeled \textit{Ours}, bottom-left) preserves intact foreground geometry against a smooth planar wall, whereas baselines exhibit rectangular mosaic streaks ($\pi^3$), depth posterization (MASt3R), bloated mirrors with a top plume (VGGT), right-mirror breakup (MapAnything), or flying-pixel veils (DA3, VGGT-$\Omega$).}
\label{fig:qualitative_depth_comparison_Booster_point}
\end{figure*}

\begin{figure*}[p]
\centering
\includegraphics[width=\textwidth,height=\textheight,keepaspectratio]{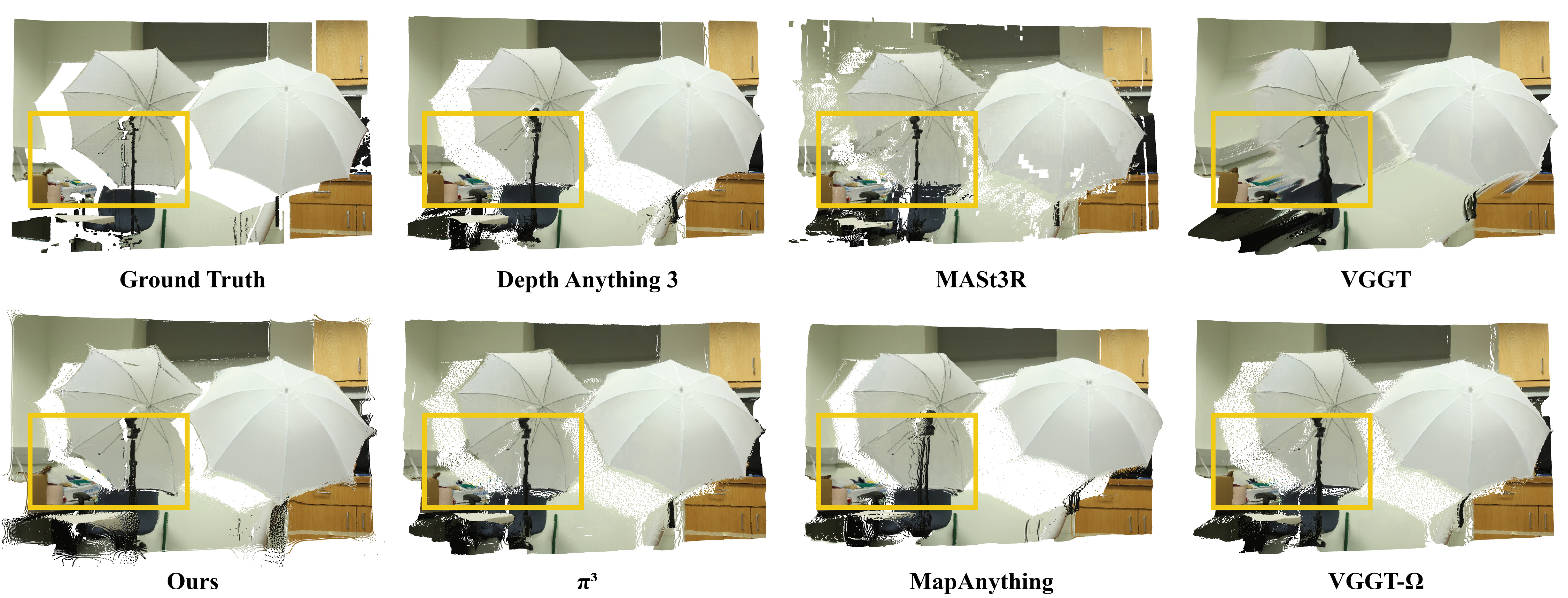}
\caption{\textbf{Qualitative comparison of 3D point map estimation on Middlebury 2014 (\textit{umbrella}).} Solid yellow boxes highlight the lower-left umbrella canopy, vertical light stand, and adjacent disocclusion gaps. \textit{Magnifier3R} (labeled \textit{Ours}, bottom-left) preserves sharp polygonal rims, a single aligned stand pole, and clean disocclusion spaces, avoiding the doubled stand of MapAnything, diagonal rubber-sheet stretching of VGGT, canopy holes of MASt3R, and flying-pixel clouds of DA3, $\pi^3$, and VGGT-$\Omega$.}
\label{fig:qualitative_depth_comparison_Middlebury_point}
\end{figure*}

\subsection{Training Setup and Hardware Environment}
We initialize \textit{Magnifier3R} with the pretrained weights of VGGT-$\Omega$~\cite{wang2026vggt}. Training proceeds in two decoupled stages while keeping the DINOv3 vision backbone and the dense prediction head strictly frozen throughout. In the first stage (attention adaptation, Section~\ref{sec:training}), low-rank adapters with rank $r=8$ and scaling factor $\alpha=8$ are integrated into the joint query--key--value and output projections of both the tile-wise and global attention blocks, with the camera head also kept frozen. In the second stage, we freeze the attention backbone and learned LoRA adapters and fine-tune only the camera head to align pose estimation to the tile-enriched features.

To balance throughput and numerical precision, we adopt a mixed-precision training: patch embedding and attention computations in TWAA are executed in \texttt{bfloat16}, whereas the camera and dense prediction heads as well as loss computations are performed in \texttt{float32}. Gradient checkpointing is enabled across all transformer blocks to reduce memory consumption. All training and evaluation procedures are conducted on a server equipped with dual Intel Xeon Gold 6133 CPUs and two NVIDIA RTX 4090 GPUs (24~GB VRAM each) running Ubuntu 22.04. Further implementation configurations are available on our project page.

\subsection{Austria Evaluation Protocol and Pseudo-GT Construction}
\label{ssec:supp_austria_eval}

\noindent\textbf{Stratified Multi-View Evaluation subset.}
The full Austria aerial dataset contains 250 ultra-high-resolution images (14K oblique and 20K nadir views) that exceed the memory capacity of existing feed-forward multi-view methods in a single forward pass. We therefore construct a spatially stratified evaluation subset comprising 15 four-view groups (60 view slots spanning 47 unique views). Specifically, 14 groups each consist of three 14K oblique images and one overlapping 20K nadir image, while the remaining group forms a $2 \times 2$ block of nadir images.These groups cover both dense urban structures and vegetated areas with varying camera baselines.

\noindent\textbf{PhotoScan Dense Pseudo-GT Generation.}
Since airborne laser scanning (ALS) ground truth is unavailable for Austria, we derive dense pseudo-ground-truth depth maps and 3D point clouds from an Agisoft PhotoScan dense reconstruction containing 1.66 billion oriented vertices, together with its calibrated camera poses and full sensor parameters (focal length, principal point offset, affine terms $b_1, b_2$, and Brown--Conrady radial and tangential distortion coefficients $k_1, k_2, k_3, p_1, p_2$). For each evaluation view, oriented vertices are projected onto a stride-4 image grid under the exact sensor distortion model using camera-facing normal backface culling and Z-buffering without interpolation (retaining the nearest visible depth per pixel). To remove isolated Z-buffer speckles, a $3 \times 3$ neighborhood filter is employed to retain pixels with at least four valid neighbors and a relative depth deviation within $2.5\%$ of the $3 \times 3$ median depth, yielding $84.6\%$--$98.8\%$ valid pixel coverage across all 47 views. Metric scale (meters per reconstruction unit) is calibrated per group in a local East–North–Up (ENU) coordinate system derived from camera GPS metadata.

\noindent\textbf{Zero-GT Alignment and Scoring Protocol.}
All methods are  strictly evaluated without ground-truth cameras, intrinsics, or metric scale priors at inference time, using identical image groups and scoring code. For depth estimation, the predicted depth map of each method is mapped back to the original image coordinates using the inverse preprocessing affine transformation. Depth predictions are sampled at 250,000 deterministic valid pseudo-GT pixels per view and aligned via least-squares affine fltting ($\hat{z}' = s\hat{z} + b$) independently for each view before computing AbsRel, RMSE (m), and threshold accuracy. For 3D point map estimation, predicted depths are back-projected into a common coordinate system for each group using the estimated camera parameters. An Umeyama $\mathrm{Sim}(3)$ transformation is estimated from a deterministically selected $25\%$ subset of matched points and applied to the remaining $75\%$ held-out points to measure bidirectional nearest-neighbor Accuracy (Acc.) and Completeness (Comp.) in meters. For \textit{Magnifier3R}, cross-scale fusion anchors tile-level predictions to the full-image branch in log-depth space via zero-GT frequency-band matching (coarse grid $8 \times 8$, cutoff $16 \times 16$), preserving global scene geometry while incorporating fine local tile detail.

\section{Training Loss Formulations}
\label{sec:training_losses}
Recall the joint training objective in Eq.~\eqref{eq:training_loss}:
\begin{equation}
    \mathcal{L}_{\mathrm{attn}}
    = \lambda_{\mathrm{cam}}\mathcal{L}_{\mathrm{cam}}
    + \lambda_{\mathrm{global}}\mathcal{L}_{\mathrm{global}}
    + \lambda_{\mathrm{tile}}\mathcal{L}_{\mathrm{tile}},
\end{equation}
where we set $\lambda_{\mathrm{cam}} = 5.0$, $\lambda_{\mathrm{global}} = 5.0$, and $\lambda_{\mathrm{tile}} = 1.0$.

\subsection{Camera Pose Loss (\texorpdfstring{$\mathcal{L}_{\mathrm{cam}}$}{L\_cam})}
Each predicted camera encoding $g_i = (q_i, t_i, f_i)$ is supervised against the ground-truth encoding $g_i^* = (q_i^*, t_i^*, f_i^*)$ via a weighted combination of single-view and pairwise relative terms:
\begin{equation}
\begin{aligned}
    \mathcal{L}_{\mathrm{cam}} &= \lambda_T \mathcal{L}_{\mathrm{trans}} + \lambda_R \mathcal{L}_{\mathrm{rot}} \\
    &\quad + \lambda_f \mathcal{L}_{\mathrm{fov}} + \lambda_{\mathrm{pw}} \mathcal{L}_{\mathrm{pw}},
\end{aligned}
\end{equation}
with $\lambda_T = 2.0$ and $\lambda_R = \lambda_f = \lambda_{\mathrm{pw}} = 1.0$. Specifically, translation is normalized by the scene translation scale $s^* = \mathrm{clamp}(\frac{1}{N}\sum_{i=1}^N \|t_i^*\|_2,\, 0.25,\, 4.0)$, and the rotation term resolves quaternion sign ambiguity via $s_i = \arg\min_{s\in\{\pm 1\}} \|q_i - s q_i^*\|_1$:
\begin{align}
    \mathcal{L}_{\mathrm{trans}} &= \frac{1}{N}\sum_{i=1}^N \frac{\|t_i - t_i^*\|_1}{s^*}, \\
    \mathcal{L}_{\mathrm{fov}} &= \frac{1}{N}\sum_{i=1}^N \|f_i - f_i^*\|_1, \\
    \mathcal{L}_{\mathrm{rot}} &= \frac{1}{N}\sum_{i=1}^N \Big( \|q_i - s_i q_i^*\|_1 \nonumber \\
    &\qquad\qquad\quad + 0.1\big(1 - |\hat{q}_i \cdot \hat{q}_i^*|\big) \Big),
\end{align}
where $\hat{q}_i$ and $\hat{q}_i^*$ denote $\ell_2$-normalized quaternions. In addition, the pairwise relative pose loss $\mathcal{L}_{\mathrm{pw}}$ constrains all view pairs $(i,j)$ with $i < j$ using relative rotations $R_{j\leftarrow i} = R_j R_i^\top$ (where $R_i$ is the rotation matrix corresponding to $q_i$) and relative translations $t_{j\leftarrow i} = t_j - R_{j\leftarrow i} t_i$:
\begin{equation}
\begin{aligned}
    \mathcal{L}_{\mathrm{pw}} &= \frac{2}{N(N-1)}\sum_{i<j} \Big( \|R_{j\leftarrow i} - R_{j\leftarrow i}^*\|_F^2 \\
    &\quad + \|t_{j\leftarrow i} - t_{j\leftarrow i}^*\|_1 + 2.0\,\mathcal{L}_{\mathrm{dir}}(t_{j\leftarrow i}, t_{j\leftarrow i}^*) \Big),
\end{aligned}
\end{equation}
where $\mathcal{L}_{\mathrm{dir}}$ stabilizes the relative translation direction:
\begin{equation}
\begin{aligned}
    \mathcal{L}_{\mathrm{dir}}(u, v) = \log\!\Big(1 + \max\big(&\|[u,1]\|_2\|[v,1]\|_2 \\
    &- [u,1]\cdot[v,1],\, 0\big)\Big).
\end{aligned}
\end{equation}

\subsection{Global and Tile Depth Losses (\texorpdfstring{$\mathcal{L}_{\mathrm{global}}$ and $\mathcal{L}_{\mathrm{tile}}$}{Global and Tile Depth Losses})}
To eliminate metric scale ambiguity while preserving relative scene proportions, ground-truth depths are normalized by the global scene scale $s_{\mathrm{global}}$ as $\tilde{D}^* = D^* / s_{\mathrm{global}}$. For the global views, $\mathcal{L}_{\mathrm{global}}$ combines absolute and inverse-depth-weighted $\ell_1$ errors over valid pixels $(u,v) \in M$:
\begin{equation}
\begin{aligned}
    \mathcal{L}_{\mathrm{global}}(D, \tilde{D}^*) &= \frac{1}{|M|}\sum_{(u,v)\in M} \big(\alpha_{\mathrm{abs}} + \alpha_{\mathrm{rel}}\, w_{\mathrm{rel}}(u,v)\big) \\
    &\qquad\qquad\quad \times \left|D(u,v) - \tilde{D}^*(u,v)\right|,
\end{aligned}
\end{equation}
where $\alpha_{\mathrm{abs}} = 1.0$, $\alpha_{\mathrm{rel}} = 0.2$, $\bar{D}^*$ is the valid-pixel mean of $\tilde{D}^*$, per-pixel regression values are upper-clamped at $100$, and the inverse-depth weight $w_{\mathrm{rel}}(u,v)$ is given by:
\begin{equation}
\begin{aligned}
    w_{\mathrm{rel}}(u,v) = \mathrm{clamp}\!\Big(&\big(\max(\tilde{D}^*(u,v),\, 0.1\bar{D}^*) + 10^{-6}\big)^{-1}, \\
    &0.1,\, 10.0\Big).
\end{aligned}
\end{equation}
For each high-resolution tile $k \in \mathcal{T}$ supervised against its corresponding scene-scale-normalized ground-truth crop $\tilde{D}_k^* = D_k^* / s_{\mathrm{global}}$ on valid mask $M_k$, the tile depth loss applies a joint linear and relative $\ell_1$ penalty:
\begin{equation}
\begin{aligned}
    \mathcal{L}_{\mathrm{tile}} &= \frac{1}{|\mathcal{T}|}\sum_{k \in \mathcal{T}} \frac{1}{|M_k|}\sum_{(u,v)\in M_k} \\
    &\quad \Bigg( \left|D_k(u,v) - \tilde{D}_k^*(u,v)\right| \\
    &\quad + 0.2\,\frac{\left|D_k(u,v) - \tilde{D}_k^*(u,v)\right|}{\max\big(\tilde{D}_k^*(u,v),\, 10^{-6}\big)} \Bigg).
\end{aligned}
\end{equation}

\section{Additional Experiments}
\label{sec:supp_experiments}
\subsection{Qualitative Evaluation at 20K Resolution}
Fig.~\ref{fig:qualitative_depth_comparison_20K} presents a qualitative comparison on the 20K Austria scene ($20544 \times 14016$ pixels). At this ultra-high resolution, full-image feed-forward baselines (Depth Anything 3, VGGT, $\pi^3$, and VGGT-$\Omega$) suffer from severe over-smoothing due to aggressive downsampling, blurring individual rooftops, courtyards, and narrow street networks into indistinct surfaces. PatchRefiner fails catastrophically due to severe dynamic range saturation, over-exposing the upper half of the scene while crushing the lower region into dark contrast clipping. Although URGT captures part of the primary road layouts and coarse large-block outlines, most dense architectural contours, rooftop structures, and foliage details remain blurry and indistinct, accompanied by an uneven global depth shift across the frame. In contrast, \textit{Magnifier3R} maintains smooth, coherent global depth transitions while preserving crisp building boundaries, well-defined courtyards, and fine tree crowns across the entire 20K canvas.

\subsection{Qualitative Evaluation on Aerial Benchmarks}
Figs.~\ref{fig:qualitative_depth_comparison_toronto}--\ref{fig:qualitative_depth_comparison_Dortmund} present qualitative depth comparisons on Toronto, Vaihingen, and Dortmund against six state-of-the-art baselines. Across all three urban aerial scenes, \textit{Magnifier3R} consistently maintains full field-of-view coverage and coherent global depth transitions while resolving fine-grained structural geometry, including separated high-rise building boundaries and corridor structures in the bottom-right region of Toronto, dense residential rooftops, narrow streets, riverbanks, and bridges in Vaihingen, as well as multi-wing courtyards and individual plaza tree crowns in Dortmund. By contrast, full-image feed-forward baselines (Depth Anything 3, VGGT, $\pi^3$, and VGGT-$\Omega$) suffer from downsampling-induced over-smoothing that merges adjacent skyscrapers, roof ridges, and courtyard interiors. Furthermore, on the portrait-format Vaihingen and Dortmund inputs, square padding further forces further reduces VGGT's effective token resolution, exacerbating spatial blurring across residential blocks and inner courtyards while introducing a pronounced lateral depth tilt in Dortmund. Meanwhile, Depth Anything 3, VGGT, and VGGT-$\Omega$ all exhibit localized dark saturation artifacts in the lower-right elevated region of Vaihingen alongside streaking noise from Depth Anything 3 in the central Toronto cluster.

When visualized using a common depth color scale for each scene, the remaining baselines exhibit more severe structural degradation across these large-format scenes. PatchRefiner collapses completely, outputting a nearly uniform featureless depth maps on Toronto and Dortmund and a smooth vertical color gradient in Vaihingen without recognizable geometry. Similarly, URGT loses most fine local boundaries due to severe contrast distortion, washing out the upper-right downtown blocks in Toronto and collapsing into faint silhouettes over a nearly uniform tint in Dortmund. Notably, although URGT captures clearer coarse contours on Vaihingen than the other five baselines, it still suffers from severe fine-detail loss and bright contrast distortion along the river corridor. These comparisons further demonstrate that joint global-local reasoning over native-resolution tiles preserves both coherent global depth structure and fine-grained local geometry across extreme resolutions and varying aspect ratios.

\subsection{Experiments on High-Resolution Benchmarks}
\label{sec:experiments_on_HR}
While the main paper focuses on ultra-high-resolution aerial imagery, we further evaluate \textit{Magnifier3R} on three standard high-resolution benchmarks, ETH3D~[\hyperref[ref:eth3d]{\textcolor{magenta}{S1}}], Booster~[\hyperref[ref:booster]{\textcolor{magenta}{S2}}], and Middlebury 2014~[\hyperref[ref:middlebury]{\textcolor{magenta}{S3}}] (spanning 2K to 6K resolutions). These experiments serve to verify cross-domain generalization to terrestrial indoor and outdoor scenes with dense metric ground truth and challenging surface properties (such as specular and transparent objects), while enabling direct quantitative comparison against patch-based high-resolution depth refinement methods.

\begin{table}[!ht]
\centering
\caption{\textbf{Depth Estimation} on ETH3D~[\hyperref[ref:eth3d]{\textcolor{magenta}{S1}}] and Booster~[\hyperref[ref:booster]{\textcolor{magenta}{S2}}] benchmarks. Best and second-best results are highlighted in \textbf{bold} and \underline{underlined}, respectively. PR and DA3 are short for PatchRefiner and DepthAnything3.}
\label{tab:depth_estimation}
\footnotesize
\setlength{\tabcolsep}{2.5pt}
\begin{tabularx}{\columnwidth}{l*{3}{>{\centering\arraybackslash}X}*{3}{>{\centering\arraybackslash}X}}
\toprule
\multicolumn{1}{c}{\multirow{3}{*}{Method}}
& \multicolumn{3}{c}{ETH3D}
& \multicolumn{3}{c}{Booster} \\
\cmidrule(lr){2-4}\cmidrule(lr){5-7}
& AbsRel & RMSE & $\delta_1$
& AbsRel & RMSE & $\delta_1$ \\
& $\downarrow$ & $\downarrow$ & $\uparrow$
& $\downarrow$ & $\downarrow$ & $\uparrow$ \\
\midrule
PR~\cite{li2024patchrefiner} & 0.1011 & 1.1995 & 88.83\% & 0.0817 & 0.1584 & 92.28\%\\
$\pi^3$~\cite{wang2026pi} & \underline{0.0609} & 0.8613 & 94.21\% & 0.0285 & 0.0781 & 98.19\%\\
DA3~\cite{lin2025depth} & 0.0727 & 0.7875 & 94.24\% & \underline{0.0283} & \underline{0.0556} & \underline{99.04\%} \\
URGT~\cite{cui2026any} & 0.0776 & 1.0031 & 91.45\%  & 0.0285 & 0.0609 & 99.02\% \\
VGGT~\cite{wang2025vggt} & 0.0722 &0.7090 & 94.21\% & 0.0364 & 0.0808 & 96.84\% \\
VGGT-$\Omega$~\cite{wang2026vggt} & 0.0659 & \underline{0.6275} & \underline{95.05\%}  & 0.0370 & 0.1319 & 97.12\% \\
\textbf{Ours} & \textbf{0.0347} & \textbf{0.4178} & \textbf{98.37\%} & \textbf{0.0138} & \textbf{0.0330} & \textbf{99.68\%} \\
\bottomrule
\end{tabularx}
\end{table}

We evaluate \textit{Magnifier3R} alongside six state-of-the-art baselines (PatchRefiner, $\pi^3$, DA3, URGT, VGGT, and VGGT-$\Omega$) on four 6K resolution scenes from ETH3D~[\hyperref[ref:eth3d]{\textcolor{magenta}{S1}}] (\textit{courtyard, kicker, pipes}, and \textit{meadow}) and on Booster~[\hyperref[ref:booster]{\textcolor{magenta}{S2}}] for quantitative depth estimation (Tab.~\ref{tab:depth_estimation}).

As shown in Tab.~\ref{tab:depth_estimation}, \textit{Magnifier3R} achieves the best performance across all metrics on both datasets. On the 6K resolution scenes of ETH3D, \textit{Magnifier3R} reduces AbsRel from 0.0609 to \textbf{0.0347} and RMSE from 0.6275 to \textbf{0.4178} compared with the respective second-best results, achieving relative error reductions of 43.0\% and 33.4\%, while improving $\delta_1$ from 95.05\% to \textbf{98.37\%}. On the 4K scenes of Booster, the improvements are even more pronounced, with AbsRel decreasing from 0.0283 to \textbf{0.0138} (a relative reduction of over 50\%) and $\delta_1$ reaching \textbf{99.68\%}.

Qualitative depth comparisons on ETH3D, Booster, and Middlebury 2014 are presented in Figs.~\ref{fig:qualitative_depth_comparison_ETH3D}--\ref{fig:qualitative_depth_comparison_Middlebury}. In the 6K \textit{pipes} from ETH3D (Fig.~\ref{fig:qualitative_depth_comparison_ETH3D}), \textit{Magnifier3R} crisply resolves the intricate network of overhead pipes, perforated cable trays, and slender vertical supports while preserving the full depth range up to the distant back wall. By contrast, full-image feed-forward baselines blur or break thin vertical structures, while PatchRefiner introduces depth bleeding from the distant corridor into gaps in the ceiling. URGT also compresses the depth range near the back wall.

In the Booster bathroom scene (Fig.~\ref{fig:qualitative_depth_comparison_Booster}), which contains challenging non-Lambertian surfaces, \textit{Magnifier3R} accurately recovers the complete geometry of the transparent plastic bottle on the reflective ceramic lid, closely matching the ground truth. URGT suffers a severe see-through failure that leaves only the opaque bottle cap visible against background wall depth. Similarly, $\pi^3$, DA3, and VGGT exhibit partial internal transparency erosion, and PatchRefiner produces vertical patch-grid streaking with wide boundary halos.

In the Middlebury \textit{umbrella} scene (Fig.~\ref{fig:qualitative_depth_comparison_Middlebury}), \textit{Magnifier3R} delineates sharp polygonal canopy edges and thin metal supports within the left umbrella.  In comparison, PatchRefiner and $\pi^3$ exhibit boundary halos, DA3 and VGGT-$\Omega$ produce jagged boundaries in overlapping regions, and URGT compresses the foreground depth range.

\subsubsection{Camera Pose Estimation}

We further evaluate our method alongside six feed-forward baselines for camera pose estimation on ETH3D~[\hyperref[ref:eth3d]{\textcolor{magenta}{S1}}] and Booster~[\hyperref[ref:booster]{\textcolor{magenta}{S2}}]. As shown in Tab.~\ref{tab:camera_pose_estimation}, \textit{Magnifier3R} consistently secures the second-best result for both metrics across the two benchmarks. On ETH3D, \textit{Magnifier3R} ranks second only to VGGT-\(\Omega\), achieving 76.48\% on AUC@$3^{\circ}$ and outperforming the third-best method, MapAnything (50.74\%), by 25.74 percentage points. Its AUC@$30^{\circ}$ reaches 97.07\%, just 0.87 percentage points below the best result (97.94\%). On Booster, \textit{Magnifier3R} ranks second only behind DA3, achieving 58.27\% on AUC@$3^{\circ}$ and 95.36\% on AUC@$30^{\circ}$. Notably, both scores outperform its backbone model VGGT-$\Omega$ (57.02\% and 94.21\%). While the leading baseline varies across the two benchmarks, \textit{Magnifier3R} consistently achieves competitive pose estimation accuracy across both datasets..

\begin{table}[!ht]
\centering
\caption{\textbf{Camera Pose Estimation} on ETH3D~[\hyperref[ref:eth3d]{\textcolor{magenta}{S1}}] and Booster~[\hyperref[ref:booster]{\textcolor{magenta}{S2}}] benchmarks. Best and second-best results are highlighted in \textbf{bold} and \underline{underlined}, respectively. DA3 is short for DepthAnything 3.}
\label{tab:camera_pose_estimation}
\footnotesize
\setlength{\tabcolsep}{2.5pt}
\begin{tabularx}{\columnwidth}{l*{2}{>{\centering\arraybackslash}X}*{2}{>{\centering\arraybackslash}X}}
\toprule
\multicolumn{1}{c}{\multirow{3}{*}{Method}}
& \multicolumn{2}{c}{ETH3D}
& \multicolumn{2}{c}{Booster} \\
\cmidrule(lr){2-3}\cmidrule(lr){4-5}
& AUC@$3^{\circ}$ & AUC@$30^{\circ}$
& AUC@$3^{\circ}$ & AUC@$30^{\circ}$ \\
& $\uparrow$ & $\uparrow$ & $\uparrow$ & $\uparrow$ \\
\midrule
MASt3R~\cite{leroy2024grounding} & 36.11\% & 69.06\% & 52.63\% & 94.12\%\\
MapAnything~\cite{keetha2026mapanything} & 50.74\% & 91.57\% & 21.05\% & 78.77\%\\
$\pi^3$~\cite{wang2026pi} & 43.52\% & 83.09\% & 38.60\% & 91.84\%\\
DA3~\cite{lin2025depth} & 50.04\% & 92.70\% & \textbf{73.68\%} & \textbf{97.28\%}  \\
VGGT~\cite{wang2025vggt} & 35.56\% & 76.72\% & 45.61\% & 92.46\%\\
VGGT-$\Omega$~\cite{wang2026vggt} & \textbf{82.41\%}  & \textbf{97.94\%} & 57.02\% & 94.21\%\\
\textbf{Ours} & \underline{76.48\%} & \underline{97.07\%} & \underline{58.27\%} & \underline{95.36\%}\\
\bottomrule
\end{tabularx}
\end{table}

\subsubsection{Point Map Estimation}

\begin{table}[!ht]
\centering
\caption{\textbf{Point Map Estimation} on ETH3D~[\hyperref[ref:eth3d]{\textcolor{magenta}{S1}}], Booster~[\hyperref[ref:booster]{\textcolor{magenta}{S2}}] and Middlebury~[\hyperref[ref:middlebury]{\textcolor{magenta}{S3}}] benchmarks. Best and second-best results are highlighted in \textbf{bold} and \underline{underlined}, respectively. DA3 is short for DepthAnything 3.}
\label{tab:point_map_estimation}
\footnotesize
\setlength{\tabcolsep}{2.5pt}
\begin{tabularx}{\columnwidth}{l*{2}{>{\centering\arraybackslash}X}*{2}{>{\centering\arraybackslash}X}*{2}{>{\centering\arraybackslash}X}}
\toprule
\multicolumn{1}{c}{\multirow{3}{*}{Method}}
& \multicolumn{2}{c}{ETH3D}
& \multicolumn{2}{c}{Booster}
& \multicolumn{2}{c}{Middlebury} \\
\cmidrule(lr){2-3}\cmidrule(lr){4-5}\cmidrule(lr){6-7}
& Acc. & Comp.
& Acc. & Comp.
& Acc. & Comp.\\
& $\downarrow$ & $\downarrow$ & $\downarrow$ & $\downarrow$ & $\downarrow$ & $\downarrow$\\
\midrule
MASt3R~\cite{leroy2024grounding} & 0.791 & 0.925 & 0.050 & 0.054 & 0.062 & 0.056 \\
MapAnything~\cite{keetha2026mapanything} & \underline{0.131} & \underline{0.162} & 0.031 & 0.028 & 0.059 & 0.055\\
$\pi^3$~\cite{wang2026pi} & 0.152 & 0.185 & \underline{0.024} & \underline{0.025} & 0.055 & 0.055 \\
DA3~\cite{lin2025depth} & 0.230 & 0.189 & 0.027 & \underline{0.025} & \underline{0.044} & \underline{0.041} \\
VGGT~\cite{wang2025vggt} & 0.454 & 0.906 & 0.032  & 0.027 & 0.068 & 0.071 \\
VGGT-$\Omega$~\cite{wang2026vggt} & \textbf{0.130} & 0.168 & 0.031 & 0.040 & 0.049 & 0.042 \\
\textbf{Ours} & \underline{0.131} & \textbf{0.161} & \textbf{0.014} & \textbf{0.013} & \textbf{0.034} & \textbf{0.029} \\
\bottomrule
\end{tabularx}
\end{table}

Point map estimation is quantitatively evaluated on ETH3D~[\hyperref[ref:eth3d]{\textcolor{magenta}{S1}}], Booster~[\hyperref[ref:booster]{\textcolor{magenta}{S2}}], and Middlebury~[\hyperref[ref:middlebury]{\textcolor{magenta}{S3}}]. As shown in Tab.~\ref{tab:point_map_estimation}, \textit{Magnifier3R} achieves the best completeness across all three benchmarks while delivering the top accuracy on both Booster and Middlebury. On Booster, the improvement are especially remarkable, with accuracy decreasing from 0.024 to \textbf{0.014} and completeness from 0.025 to \textbf{0.013}, which reduces the errors by over \textbf{40\%} relative to the second-best baselines. On Middlebury, \textit{Magnifier3R} lalso outperforms all baselines on both metrics, improving accuracy from 0.044 to \textbf{0.034} and completeness from 0.041 to \textbf{0.029}. On ETH3D, our method achieves the best completeness (\textbf{0.161}), surpassing MapAnything (0.162), and ranks second in accuracy (0.131), with a difference of only 0.001 from VGGT-$\Omega$.

Figs.~\ref{fig:qualitative_depth_comparison_ETH3D_point}--\ref{fig:qualitative_depth_comparison_Middlebury_point} present qualitative 3D point map comparisons against six baselines, where solid yellow boxes highlight challenging structural and occlusion regions across all methods.

In the ETH3D \textit{pipes} scene (Fig.~\ref{fig:qualitative_depth_comparison_ETH3D_point}, yellow box covering the cross-corridor ceiling pipes, recessed back alcove, cylindrical bin, right-hand cabinets, and floor), \textit{Magnifier3R} reconstructs dense, continuous cabinet and floor surfaces that fill gaps in the reference LiDAR point cloud while preserving straight horizontal pipes and sharp orthogonal wall junctions. In contrast, MASt3R shatters this region into jagged scanline strips, VGGT disperses the cabinets and floor into sparse vertical point columns alongside a severely bowed left wall, $\pi^3$ leaves regularly spaced holes in the cabinet doors and floor, whereas DA3 and VGGT-$\Omega$ exhibit geometric discontinuities along the horizontal ceiling pipes, and MapAnything produces a misaligned duplicate orange wall protruding near the right boundary of the highlighted region.

In the Booster \textit{motorcycle} scene (Fig.~\ref{fig:qualitative_depth_comparison_Booster_point}), \textit{Magnifier3R} keeps the transparent windshield and both slender mirror stalks, maintaining clear geometric separation between the foreground objects and the planar background wall. In comparison, $\pi^3$ shatters the windshield and wall into coarse rectangular mosaic streaks, MASt3R exhibits blotchy depth posterization that collapses upper-windshield separation, VGGT bloats the thin mirrors into fuzzy blobs with an upward stray-point plume, MapAnything splits open the right mirror and shreds the right windshield rim, and DA3 and VGGT-$\Omega$ leave speckled flying-pixel veils across the parallax gap (with faint blocky wall steps in VGGT-$\Omega$).

In the Middlebury \textit{umbrella} scene (Fig.~\ref{fig:qualitative_depth_comparison_Middlebury_point}), \textit{Magnifier3R} preserves crisp polygonal canopy edges, a single well-aligned vertical stand pole, and clean empty disocclusion regions. MapAnything exhibits duplicated support poles due to cross-view misalignment, while VGGT produces pronounced geometric stretching and MASt3R leaves irregular holes in the canopy. DA3, $\pi^3$, and VGGT-$\Omega$ all exhibit dense clusters of floating points in disoccluded regions.

\section{Further Insights and Limitations}
\label{sec:supp_limitations}

\noindent\textbf{Memory Scalability and Time Consumption.}
Although \textit{Magnifier3R} reconstructs large-format UHR scenes on a single consumer-grade GPU, the additional tile tokens inevitably increase the attention sequence length, increasing both memory consumption and inference time. While the method efficiently handles typical multi-view inputs, however, extending joint cross-view attention to city-scale collections of hundreds or thousands of UHR images remains challenging due to memory and computational constraints. Hierarchical view clustering, streaming attention, and adaptive token pruning are promising directions to address both bottlenecks.

\noindent\textbf{Purely Nadir Views.}
Beyond memory constraints, we observe that \textit{Magnifier3R} remains limited on purely nadir ultra high-resolution aerial captures where oblique observations are absent. Given that our training data primarily consist of high-resolution images from well-observed general viewpoints, the model has limited exposure to strictly top-down configurations. This viewpoint distribution gap leads to less accurate depth predictions and consequently degrades the back-projected 3D point maps. Incorporating dedicated nadir aerial imagery into training is a promising direction to mitigate this limitation.

\clearpage
\renewcommand{\refname}{Supplementary References}

\end{document}